# Forecasting Global Ocean Eddies with Physics-Informed Deep Learning

Chengqing Yu[a,b,1], Mingfang Miao[c,1], Zeyu Ding[c], Zezhi Shao[a], Tangwen Qian[a], Bin Xu[a], Zhongbin Sun[c,d], Yongjun Xu [a,b,*], Fei Wang[a,b,*], Zhiwei Zhang[c,d,e,*]

[a] State Key Laboratory of AI Safety, Institute of Computing Technology, Chinese Academy of Sciences, Beijing, 100190, China

[b] University of Chinese Academy of Sciences, Beijing, 100049, China

[c] State Key Laboratory of Physical Oceanography/Key Laboratory of Ocean Observation and Information of Hainan Province, Sanya Oceanographic Institution, Ocean University of China, Qingdao/Sanya, China

[d] Sanya Oceanographic Laboratory, Sanya, China

[e] Laboratory for Ocean Dynamics and Climate, Qingdao Marine Science and Technology Center, Qingdao, China

[*] **Corresponding Authors:** Yongjun Xu, Fei Wang, and Zhiwei Zhang (xyj@ict.ac.cn, wangfei@ict.ac.cn, zzw330@ouc.edu.cn)

[1] These authors contributed to the work equally and should be regarded as co-first authors

# Abstract

Mesoscale eddies, spanning tens to hundreds of kilometers, transport ocean heat, nutrients, and energy on daily to weekly timescales, dominating and influencing marine ecosystems, species distribution, and ocean – atmosphere interactions. Therefore, accurate forecasting of global ocean eddies is crucial for marine ecosystem management and understanding Earth system evolution. Deep learning resolves the trade-off between accuracy and efficiency in numerical models, but it struggles to address the spatial-temporal heterogeneity among eddies caused by Earth system evolution, presenting scientific challenges for global forecasting. To this end, we propose GC-EdCastX, a physics-informed deep learning model trained on 27-year datasets. It introduces general physical formulas and geographic factors to construct physical knowledge, while incorporating reversible adaptive normalization and multi-scale modeling as physical constraints, solving challenges posed by heterogeneity. GC-EdCastX reduces errors by up to 57% compared to state-of-the-art models. The incorporation of physical information leads to improvements of up to 43% in GC-EdCastX. The physical information can be transferred to other models, reducing their errors by up to 45%. The physics-informed paradigm further ensures the physical consistency and practical value of GC-EdCastX forecasting results. Our results highlight that using Physics-Informed Deep Learning to address heterogeneity is a promising research paradigm for global forecasting.

# Introduction

The ocean, covering about 71% of the Earth’s surface, is crucial for global ecology, climate regulation, and resource development[1-5]. Mesoscale eddies, with spatial scales ranging from tens to hundreds of kilometers, dominate evolution in ocean phenomena and are key components of the oceanic kinetic energy reservoir[6-8]. They play a critical role in distributing ocean heat, transporting energy and materials, regulating temperature-salinity structures, and shaping marine ecosystems[9,10]. Additionally, mesoscale eddies affect key meteorological factors such as coastal air temperature, humidity, wind fields, and precipitation through their interactions with the ocean-atmosphere system, significantly impacting regional climate regulation and ecosystem management[11,12]. Therefore, accurately forecasting the movement and state of mesoscale eddies is crucial for understanding oceanic energy transfer, heat balance, material transport, and global climate change[13-15].

Over the past few decades, classic mesoscale eddy forecasting has primarily focused on statistical and numerical models[16]. The former estimates eddy parameters, such as velocity and acceleration, and uses mathematical formulas to predict their future changes[8]. The latter utilizes historical states of eddies and partial differential equations to model eddy dynamics and generate forecasts[17]. While these models offer strong interpretability, using them to achieve global forecasting remains a challenging issue both computationally and scientifically. Specifically, the high computational complexity of traditional models limits their ability to fully exploit eddy-related data (such as topography and atmospheric conditions), making it difficult for them to capture the interactions between mesoscale eddies and the Earth system, and this limited data utilization fundamentally restricts the effectiveness of classic models for global forecasting[18].

At present, the emergence of deep learning has introduced a new data-driven paradigm that effectively balances computational efficiency and performance, thereby overcoming the limitations of traditional models[19-22]. In mesoscale eddy forecasting, deep learning models can simultaneously leverage the historical state parameters of eddies (such as trajectory and radius) and ocean system information closely associated with them, such as Sea Surface Temperature (SST) and Sea Level Anomaly (SLA), as input features to predict the future movement and state of eddies. By mining large-scale datasets to learn the mapping between these input features and the forecasting results, deep learning models achieve superior efficiency and accuracy compared with traditional models[23-25]. However, existing deep learning-based models are typically applicable only to local ocean regions, such as the South China Sea. Once transferred to global mesoscale eddy forecasting, their performance declines significantly[26]. The core reason behind this phenomenon is that deep learning models tend to learn large-scale, dominant distribution patterns from data while neglecting smaller-scale yet important dynamic evolutions that are essential components of global eddy data. Specifically, the movement of eddies is influenced not only by periodic external forces such as the Coriolis effect and large-scale ocean circulation, but also by various local forces, including wind fields and topography[27]. These local forces exhibit different dynamic evolutions across regions and seasons and lead to pronounced **spatial–temporal heterogeneity** among mesoscale eddies worldwide. The insufficient modeling of this phenomenon is a key factor undermining the global forecasting capability of deep learning models. Therefore, effectively addressing the scientific challenges posed by spatial–temporal heterogeneity is key to achieving breakthroughs in deep-learning–based global mesoscale eddy forecasting.

Fortunately, this breakthrough seems to be arriving sooner than expected. Here, we propose GC-EdCastX, a physics-informed deep learning model, designed to integrate spatial–temporal physical knowledge and physical constraints to model heterogeneity and forecast global mesoscale eddies. At the data level, based on expert knowledge, we incorporate a set of general physical formulas (such as kinetic energy, vorticity, and deflection angle) to construct the eddy’s physical parameters as temporal features, while also introducing geographical factors closely related to eddies, including wind fields, topography, SST, and SLA, as background information. These features are utilized as spatial-temporal physical knowledge to constrain the model and can also provide more comprehensive information to reflect heterogeneity. At the model-architecture level, while fully extracting and integrating spatial–temporal physical knowledge, GC-EdCastX introduces reversible adaptive normalization and multi-scale modeling as physical constraints to enable the separation and fusion of local dynamic evolutions, ensuring sufficient modeling of heterogeneity. Overall, by incorporating physical information into deep learning, GC-EdCastX effectively addresses the challenges posed by the heterogeneity of mesoscale eddies across different regions and time periods, enabling accurate forecasting of their movement and state.

A detailed experimental analysis using the global mesoscale eddy dataset from 1993 to 2019 (27 years in total) shows that GC-EdCastX achieves satisfactory and accurate forecasting results in both global and regional seas. Compared with state-of-the-art models, it reduces trajectory forecasting errors by 57% and forecasting errors for other eddy-related parameters by more than 10%. Furthermore, incorporating physical information enables GC-EdCastX to reduce forecasting errors by up to 43%. This approach can also be transferred to other eddy forecasting models designed for local ocean regions, substantially improving their forecasting accuracy by up to 45%. This highlights the importance of using physics-informed deep learning to address spatial–temporal heterogeneity in global mesoscale eddy forecasting. In addition, we also conducted the physical consistency analysis. Compared with other baselines, the forecasting results of GC-EdCastX better adhere to physical constraints and physical laws, thereby ensuring the reliability of the forecasting results. Finally, GC-EdCastX can accurately predict the movement and state of both coastal eddies and eddies within the ocean, providing solid technical support for fisheries development, port safety, marine resource analysis, and ecological management.

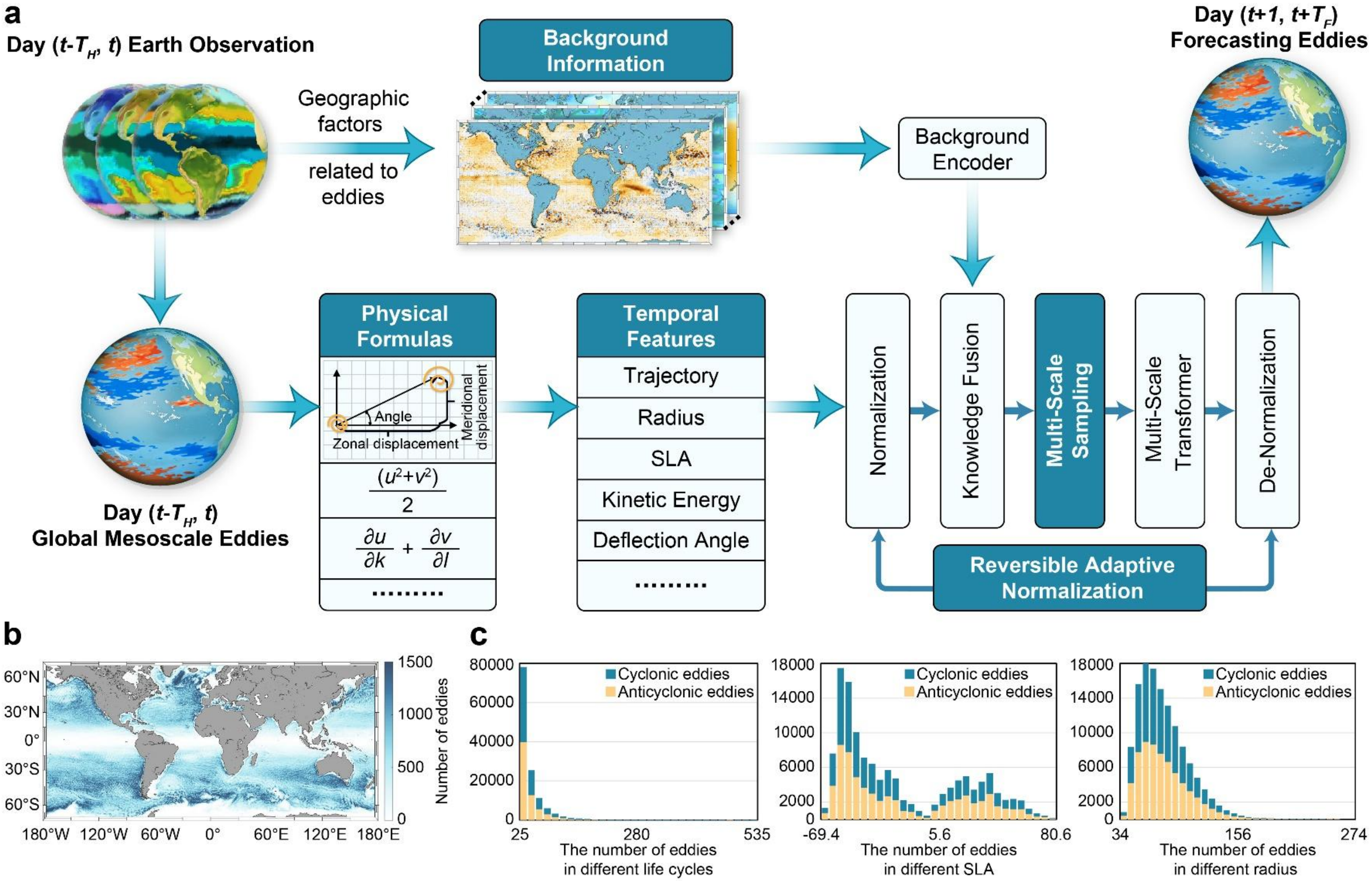

**Fig. 1. Global Distribution and Examples of Mesoscale Eddies, and the Modeling Pipeline of GC-EdCastX**. **a,** A schematic of GC-EdCastX’s architecture. First, based on Earth system observations, the basic parameters of global mesoscale eddies and the geographic factors related to eddies

are extracted. Temporal features are constructed from the eddy basic parameters using physical formulas, while the eddy-related geographic factors are used to build background information. These two features constitute the inputs of GC-EdCastX. Then, the temporal features processed by Reversible Adaptive Normalization are fully fused with the background information encoded by the background encoder, and the fused features are fed into the Multi-Scale Transformer. Finally, the outputs of the Multi-Scale Transformer are denormalized to obtain the final global eddy forecasting results. **b,** Global distribution of mesoscale eddies from 1993 to 2019[15]. The darker the color, the greater the number of eddies. It can be observed that the Gulf Stream, the Kuroshio Extension, and the Antarctic Circumpolar Current are the regions with the highest eddy abundance. **c,** The basic statistics of global mesoscale eddies, including their lifecycle, SLA, and radius.

# Overall of GC-EdCastX

Based on Earth system observations, the basic parameters of global mesoscale eddies and the geographic factors associated with eddies are extracted. Temporal features are constructed from the eddy basic parameters using physical formulas, while the eddy-related geographic factors are used to build background information. As shown in **Fig. 1 (a),** given the historical observations of the temporal features $X_{fea} \in \mathrm{R}^{T_H \times N}$ and background information $X_{back} \in \mathrm{R}^{T_H \times C \times H \times W}$ from $T_H$ time slices in history, GC-EdCastX needs to predict the nearest values $Y_{pre} \in \mathrm{R}^{T_F \times N_{pre}}$ of several important features of eddies. $T_H$ is the historical length. $T_F$ is the forecasting length. $N$ is the number of temporal features, including Trajectory, Extreme temperature, the SLA in the eddy center, Radius, Climatological monthly mean velocities, Amplitude, Kinetic energy, Vorticity, Shear deformation rate, Stretching deformation, Divergence, Coriolis parameter, and Deflection angle. $N_{pre}$ is a subset of $N$, including trajectory, temperature, radius, and SLA in the eddy center. $C$ is the number of the background information, including Sea surface temperature, Sea level anomaly, Flow field, Topography, Topography gradient, Wind velocities. $H$ and $W$ are the dimensions of the background information.

GC-EdCastX consists of three main components: Reversible Adaptive Normalization, Background Encoder, and Multi-Scale Transformer. Reversible Adaptive Normalization is used to normalize the temporal features and de-normalize the forecasting results to model heterogeneity between different eddies. Background Encoder is designed to extract key background information related to eddies as additional physical knowledge and fuse it with temporal features using a cross-attention-based knowledge fusion module. Multi-Scale Transformer captures temporal dependencies and inter-variable correlations from the temporal features after integrating background information, thereby generating accurate forecasting results. The detailed descriptions of these modules can be found in the **Materials and Methods** section.

To evaluate GC-EdCastX’s performance fully, we select the following baselines: (1) Classical models (SVR[28], VAR[29], and LightGBM[30]). (2) MLP-based models (STID[31] and Dlinear[32]). (3) Transformer-based models (Eddy-Transformer[23] and Informer[33]). (4) RNN-based models (CSA-TA-GRU[24], MesoGRU[34], and EddyTPNet[35]). The introduction of these baselines can be found in **Supplementary A.**

We use a total of 27 years of global eddy dataset, spanning from 1993 to 2019, to conduct experiments. The specific experimental setup involves the following aspects: (1) Based on references[36-38], we divide the eddy datasets into training sets, validation sets, and test sets in the ratio of 8:1:1. (2) For each eddy, we perform sampling using a sliding window with a history length of 15 and a future length of 10. All metrics are calculated as the average of the 10-step forecasting results. (3) The input features are configured according to the characteristics of each baseline, since some baselines cannot utilize background information. (4) The main hyperparameters and analysis of GC-EdCastX are shown in **Supplementary B**. The hyperparameters are mainly determined through grid search[39]. (5) We use MAE (Mean Absolute Error) and MGD (Mean Geodetic Distance) as metrics for temporal features forecasting and trajectory forecasting, respectively.

# Results

## Experimental Results on Global Forecasting

This section compares GC-EdCastX with 9 existing baselines. **Fig. 2 (a)** shows the experimental results of different models in global datasets. **Fig. 2 (b-d)** show several cases of the forecasting results in different sea areas, along with the actual eddy motion and distribution. GC-EdCastX achieves the best results across all forecasting targets. Compared with the second-best baseline, GC-EdCastX reduces the trajectory forecasting error by 57%. For other eddy-related parameters, GC-EdCastX reduces the forecasting errors by more than 10%.

At the data level, GC-EdCastX effectively integrates background information with temporal features to construct spatial-temporal physical knowledge, providing more comprehensive physical information while constraining GC-EdCastX. At the model level, GC-EdCastX introduces multi-scale sampling and reversible adaptive normalization methods as physical constraints to achieve the separation and fusion of heterogeneity. As a result, GC-EdCastX effectively addresses the challenges posed by spatial-temporal heterogeneity, demonstrating high practical value in global mesoscale vortex forecasting. Besides, its accurate forecasting of eddy movement and state provides valuable insights for marine ecological management, with applications in fisheries, disaster prevention, climate analysis, and marine resource assessment.

In contrast, baseline models, lacking full utilization of physical information, may produce physically implausible forecasts, such as reverse movement. For baselines that can leverage physical information, such as MesoGRU and CSA-TA-GRU, their modeling frameworks overlook the analysis and modeling of heterogeneity, which leads to their inability to effectively predict the movement and states of eddies.

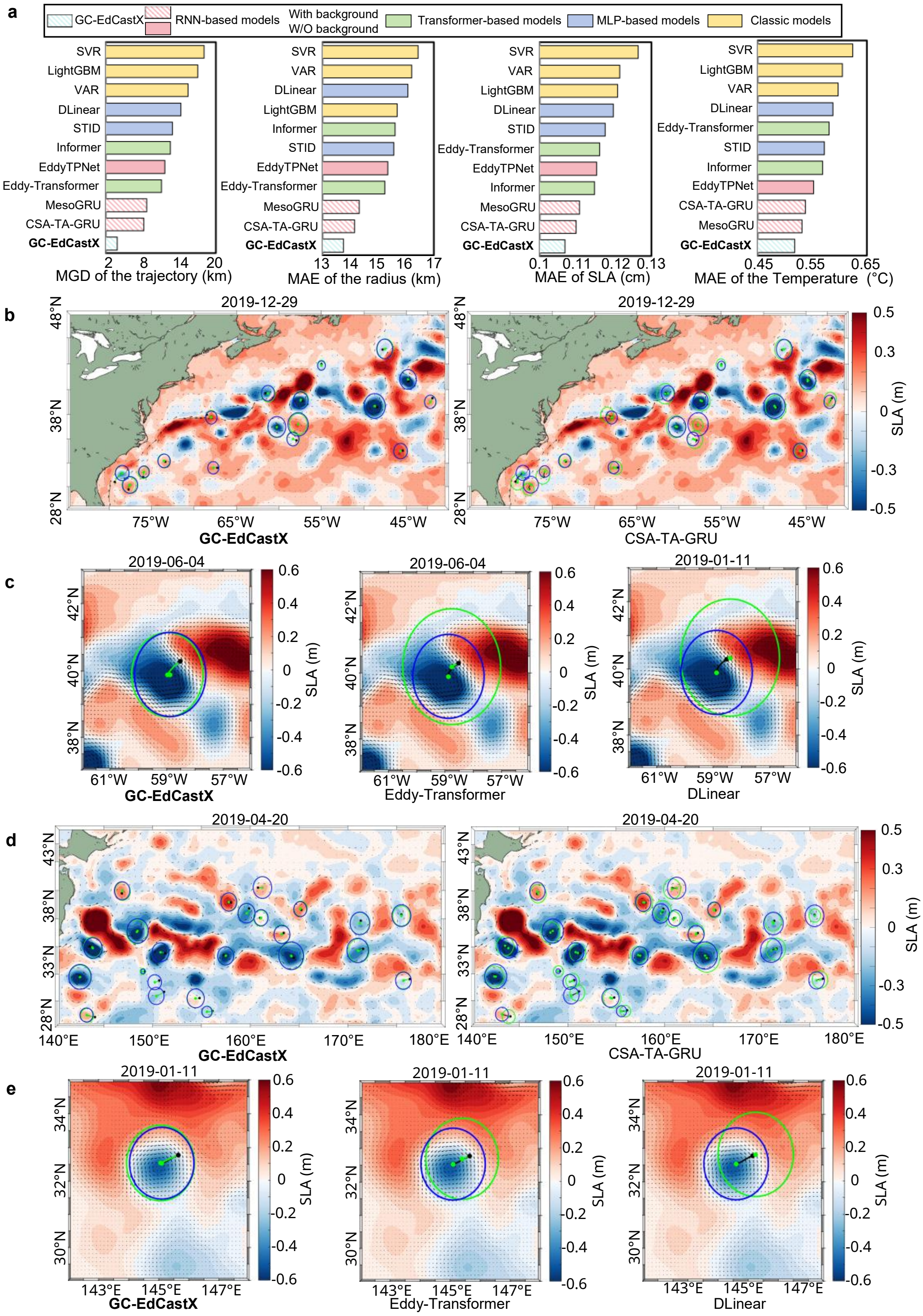

**Fig. 2. The experimental results of GC-EdCastX and several baselines on the Global dataset. a,** The bar chart represents the metrics of different models for different forecasting targets. A smaller value indicates better forecasting performance. GC-EdCastX predicts four important eddy parameters (trajectory, temperature, radius, and SLA). MGD is used as the metric for trajectory, and MAE is used for the others. **b-e,** Cases of eddy forecasting in the Gulf Stream and the Kuroshio Extension. The black dot marks the starting point. The green dot marks the ending point and the predicted

target point. The blue circle represents the true eddy boundary, and the green circle represents the predicted eddy boundary. The black line shows the true trajectory, and the green line shows the predicted trajectory. The closer the forecasting trajectory and radius are to the actual trajectory and radius, the better the model. **b** and **c,** Cases of the Gulf Stream region and selected single eddy cases. **e** and **f**, Cases of the Kuroshio Extension region and selected single eddy cases.

## Ablation Experiment on Physical Information

To further investigate the contribution of the introduced series of physical information (at the data and model levels) to GC-EdCastX, we conduct ablation experiments to assess the impact of different model components, temporal features, and background information. **Fig. 3** shows the ablation experiment results on physical information and GC-EdCastX’s forecasting results with key physical information (reversible adaptive normalization, two background information, and three temporal features) either retained or removed.

The following conclusions can be drawn: (1) Removing reversible adaptive normalization and multi-scale sampling has a significant impact on the experimental results, demonstrating that fully capturing temporal dependencies and modeling heterogeneity are crucial for the model's forecasting performance. (2) When several background information or temporal features are removed, the model’s forecasting performance drops significantly. In the background information, SLA and flow fields significantly influence the results by shaping the dynamic characteristics and movement of eddies. Temporal features like kinetic energy, vorticity, and deflection angle, which are closely related to eddy parameters, have the greatest impact. (3) Visualization shows that removing key physical information leads to large deviations in GC-EdCastX’s forecasting. Besides, removing the key physical information increases the error by up to 43%. This demonstrates the critical role of combining physical knowledge with deep learning in ensuring accurate forecasting. (4) The experimental results in this section further explore the effects of different physical information on various prediction targets, which helps researchers introduce the corresponding physical information for the required eddy parameters.

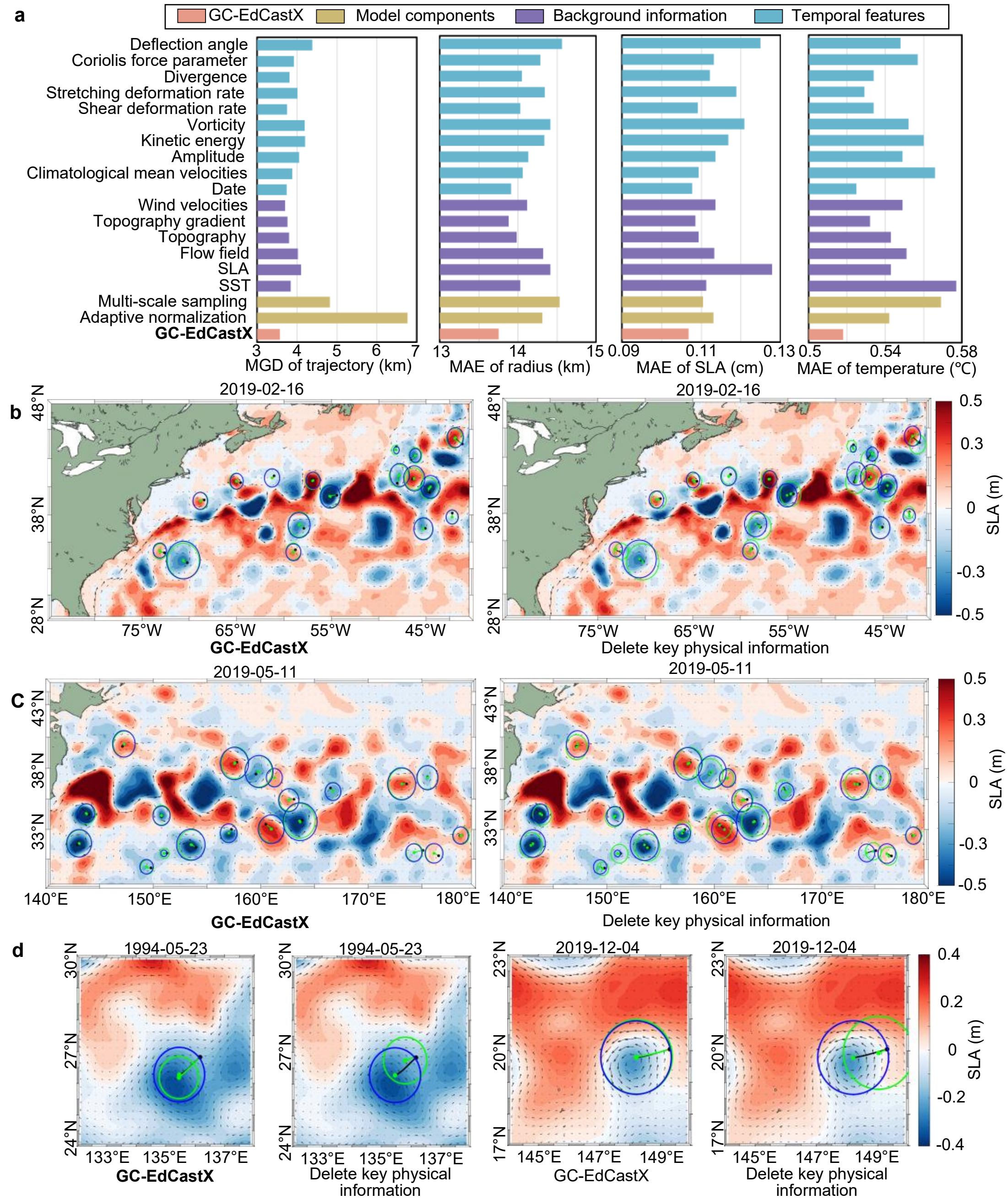

**Fig. 3. The ablation experiment results on physical information. a,** The metrics of GC-EdcastX when removing different physical information. Removing these additional pieces of physical knowledge all leads to increased error. **b-d,** Cases of real eddy dynamics and GC-EdcastX’s forecasting results with and without key physical information. After removing the most important physical knowledge, the movement state of the eddies forecasted by GC-EdCastX deviates significantly from the actual movement state. **b,** Cases of the Gulf Stream region. **c,** Cases of the Kuroshio Extension region. **d,** Cases of several single eddies in the Western Pacific.

## Case Study on Regional Datasets

In addition to global eddy forecasting, the model’s performance in local sea regions is highly valuable for specific researchers. This section presents the eddy forecasting results and the results of ablation experiments on physical information for local sea regions (The South China Sea (SCS) and the Western Pacific (WP)).

**Fig. 4** shows the overall performance of GC-EdCastX and several baselines in the SCS+WP dataset. The experimental results demonstrate that GC-EdCastX can also achieve satisfactory performance in local sea regions, which is of great significance for regional fisheries development, marine ecosystem management, and port safety.

**Fig. 5** shows several cases of GC-EdCastX and several baselines in the South China Sea and the Western Pacific Ocean. It can be observed that GC-EdCastX accurately predicts the movement and state of eddies, providing valuable references for marine ecological management and further demonstrating its practical value. Specifically, on the one hand, GC-EdCastX can effectively predict the movement of coastal eddies, providing references for fisheries and disaster prevention. On the other hand, it can predict the movement of eddies within ocean areas, supporting climate analysis and marine resource assessment. Furthermore, due to the lack of full integration of physical information, baselines are prone to predicting results that do not conform to physical laws, such as reverse movement.

**Fig. 6** shows the ablation experiment results of different physical information on the SCS+WP dataset. The experimental results demonstrate that spatial-temporal physical knowledge and key model components are effective not only on global datasets but also in local sea regions, yielding similar conclusions. This further validates the significance of the findings in this paper, namely, the importance of the research paradigm of using Physics-Informed Deep Learning to address heterogeneity.

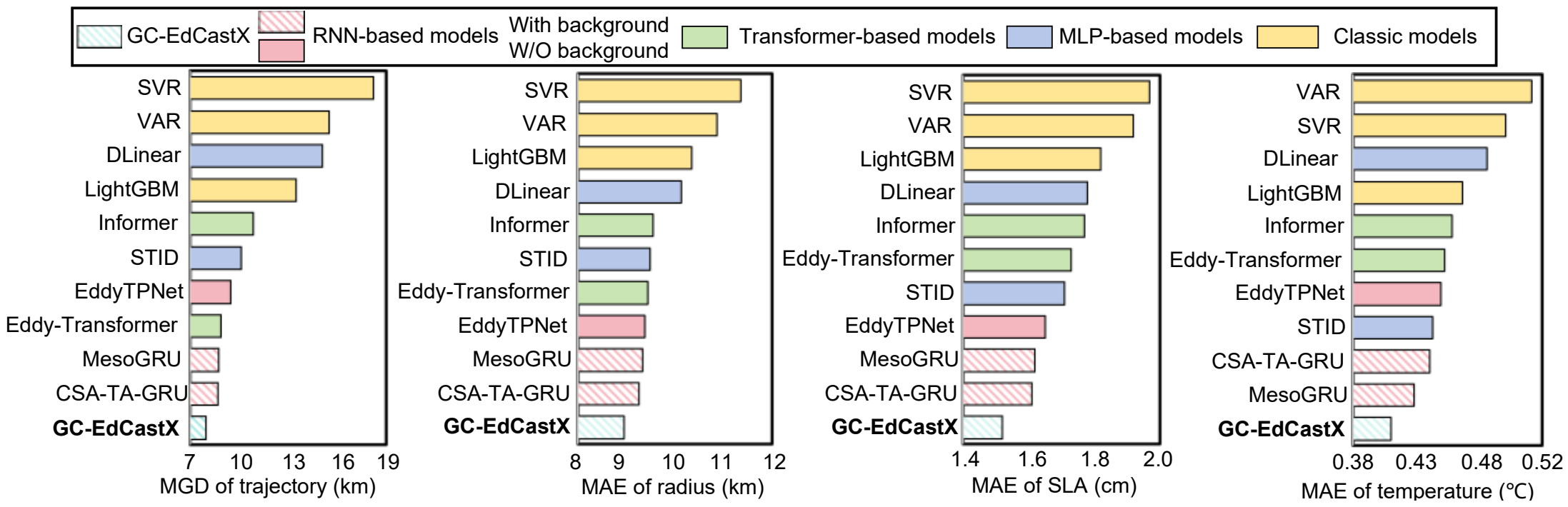

**Fig. 4. The experimental results of GC-EdCastX and several baselines on the SCS+WP dataset.** The bar chart illustrates the forecasting errors of various models on the SCS+WP dataset. A smaller value indicates better forecasting performance.

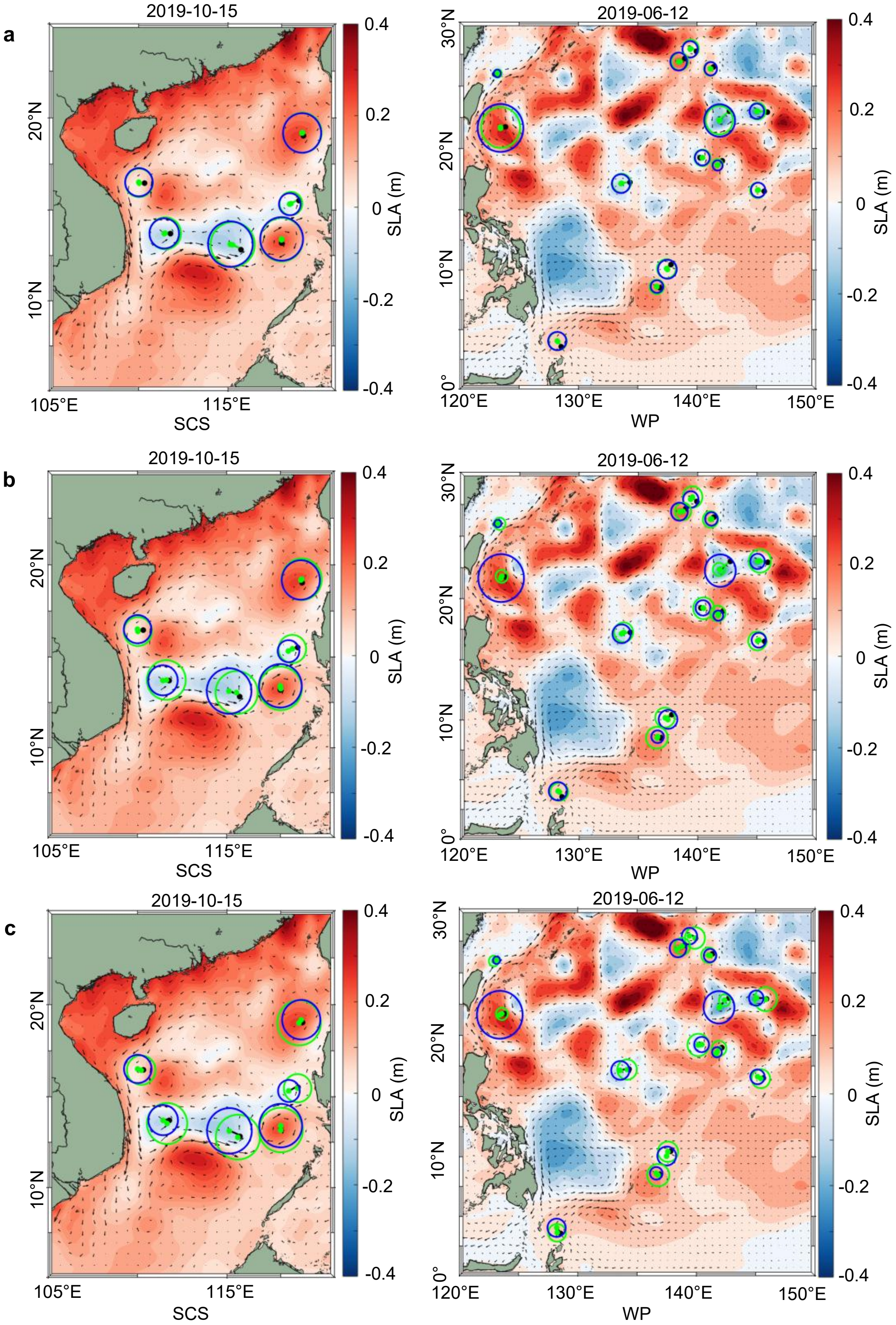

**Fig. 5.** Regional cases of eddy forecasting in the South China Sea and the Western Pacific. **a,** The actual movement state of mesoscale eddies and GC-EdCastX’s forecasting results. **b,** The actual movement state of mesoscale eddies and CSA-TA-GRU’s forecasting results. **c,** The actual movement state of mesoscale eddies and Eddy-Transformer’s forecasting results.

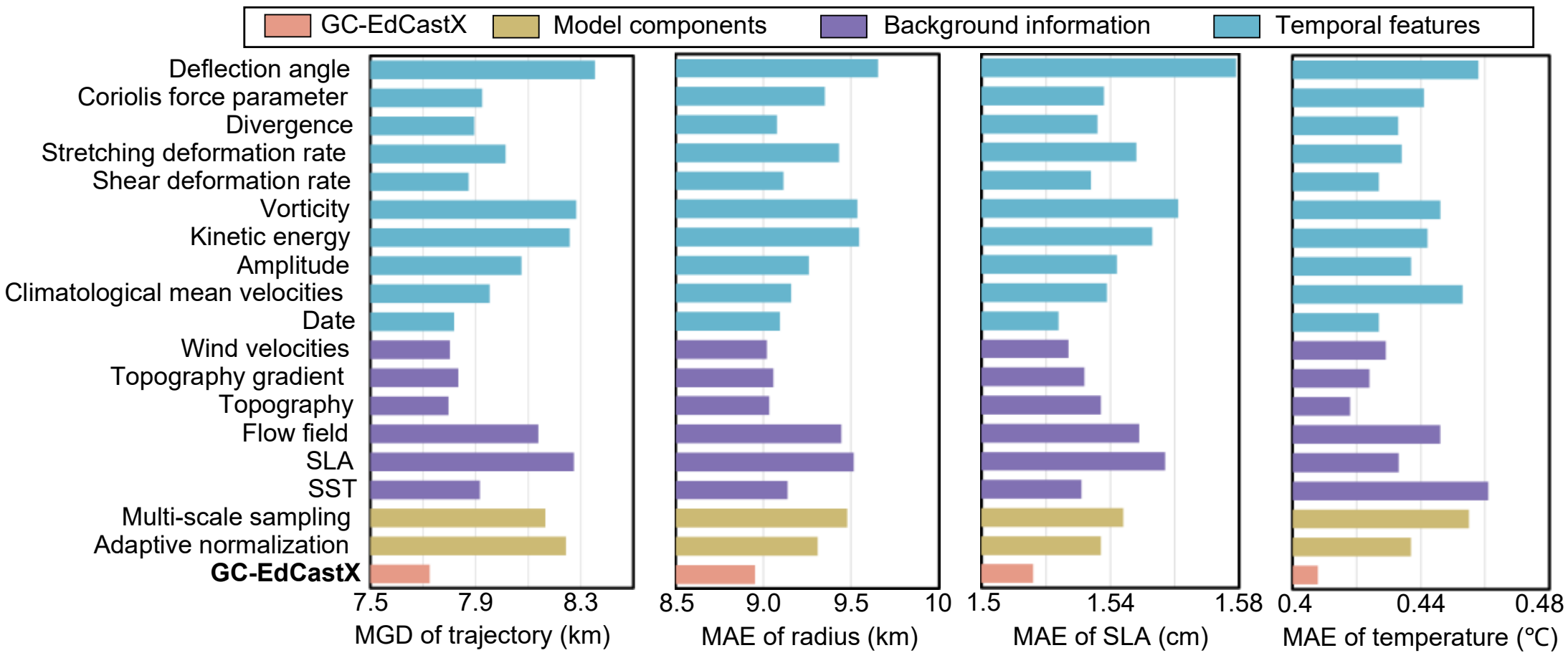

**Fig. 6. The ablation experiment results of different physical information on the SCS+WP dataset.** Removing these additional pieces of physical knowledge all leads to increased forecasting error.

## Transferability of Physical Information

The ablation experiments verify the impact of different types of physical information on the experimental results. Building on this, further exploration of the transferability of physical information can lead to important scientific discoveries for global mesoscale eddy prediction models. Therefore, this section introduces reversible adaptive normalization and the background encoder for EddyTPNet and Eddy-Transformer, and analyzes the performance improvement. Besides, we not only evaluate the performance of physical information on the global dataset but also test it on regional datasets (South China Sea (SCS) and Western Pacific (WP)). This aims to evaluate the impact of spatial–temporal heterogeneity on forecasting performance across different spatial scales and to quantify the performance gains afforded by physical information at each scale.

**Fig. 7** presents the comparative experimental results of whether EddyTPNet and Eddy-Transformer utilize the proposed physical information, along with several case studies. It can be observed that introducing the physical information significantly enhances the performance of other baselines. Specifically, for trajectory forecasting, incorporating physical information reduces the forecasting error by approximately 35% for EddyTPNet and 45% for Eddy-Transformer. Moreover, under the constraints of physical information, the model can accurately predict the motion states of eddies, consistent with physical laws. In addition, we find that the proposed physics-informed approach yields substantial performance improvements on global datasets and can also offer certain benefits on regional datasets. This further indicates that the spatial-temporal heterogeneity caused by Earth system evolution exists not only among different ocean regions, but is also widespread among different eddies within the same ocean region. Fully addressing this scientific challenge is of great significance.

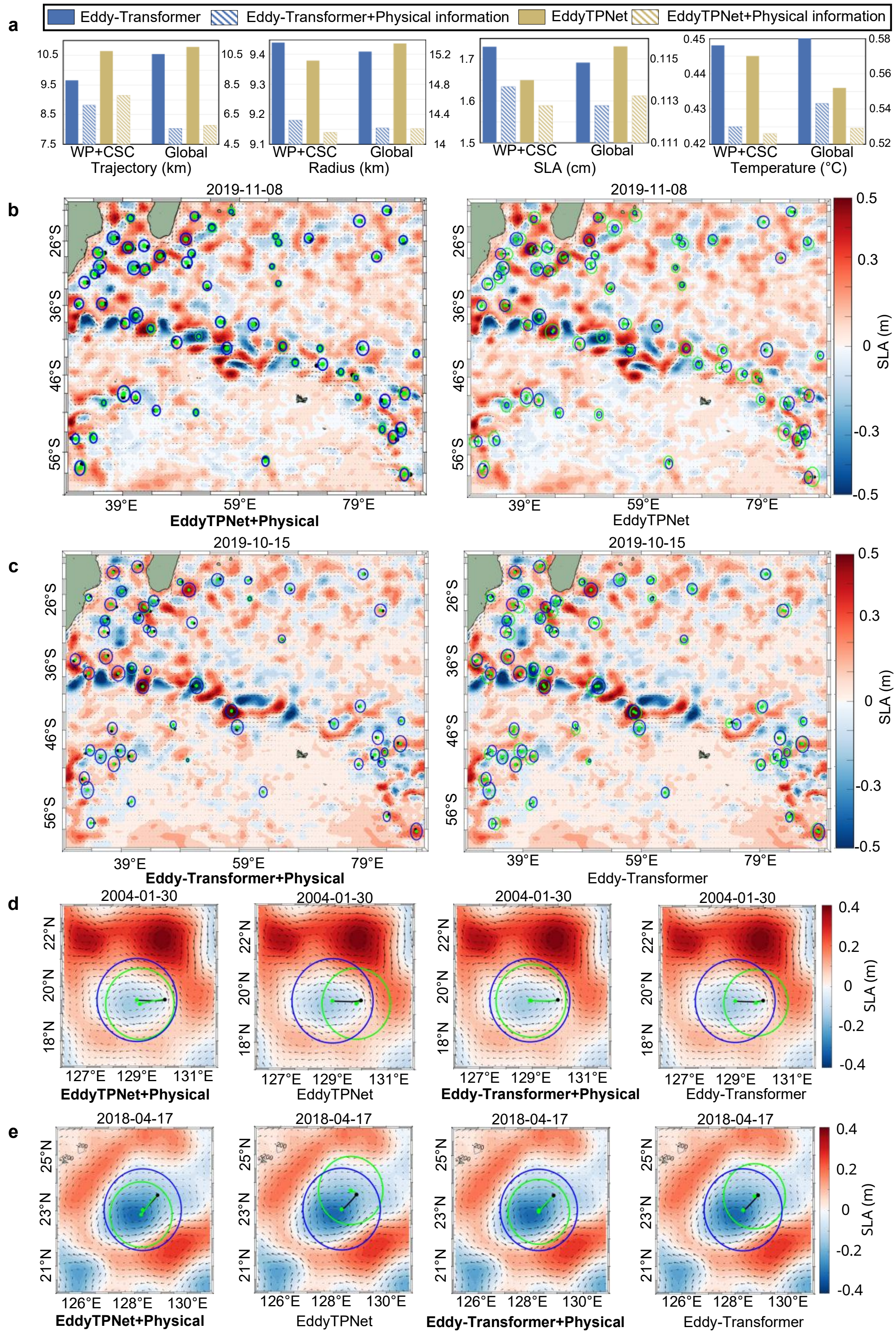

**Fig. 7.** The comparative experimental results of whether EddyTPNet and Eddy-Transformer utilize the proposed physical information. **a,** The spatial-temporal physical knowledge proposed in this paper significantly reduces the forecasting errors of EddyTPNet and Eddy-Transformer. **b-e,** The original forecasting results of EddyTPNet and Eddy-Transformer show large deviations from the actual eddy movements, whereas introducing spatial-temporal physical knowledge enables them to accurately predict eddy movements. **b,** Visualization of Eddy-Transformer in the Antarctic Circumpolar Current region. **c,** Visualization of EddyTPNet in the Antarctic Circumpolar Current region. **d** and **e,** Visualization of several cases in the Western Pacific and South China Sea.

## Physical Consistency Analysis

Performing physical consistency verification on the forecasting results further demonstrates the effectiveness of GC-EdCastX and its components. This section evaluates the physical consistency of GC-EdCastX, CSA-TA-GRU, Eddy-Transformer, DLinear, and GC-EdCastX without key physical information from the following perspectives:

(1) Matching of eddies with SLA: The eddy trajectory should overlap with the SLA region, and the trajectory should not move independently outside of the SLA region.

(2) Movement speed constraint: The instantaneous movement speed calculated from the longitude and latitude should be within the range of 1-15 cm/s (observational statistical range), avoiding excessively high speeds (e.g., > 20 cm/s) or stationary speeds (< 0.5 cm/s, unless there is a specific context).

(3) Radius validity constraint: The radius should be within the range of 10-500 km (the mesoscale eddy definition range), and the rate of change of the radius between consecutive time steps should be $\leqslant$ 5% per day (based on energy dissipation laws). There should be no abrupt changes, and the evolution of the radius size should follow a consistent pattern (either continuously increasing or decreasing).

(4) Trajectory continuity constraint: The change in longitude and latitude between consecutive time steps should not exhibit "teleportation" (i.e., the movement distance should be $\leqslant$ 3 times the observational mean), and the trajectory curvature should follow natural motion (without sharp 90° turns).

Specifically, based on the forecasting results from different models, we calculate the proportion of samples that satisfy the above physical constraints relative to the total number of samples at different forecasting lead times. **Fig. 8** shows the results of the physical consistency analysis. Based on the experimental results, it can be observed that, except for GC-EdCastX, the forecasting results of the other models exhibit substantial deviations from physical laws. In addition, as the forecasting horizon increases, the baseline models become increasingly incapable of accurately capturing the underlying physical dynamics of the data, which in turn leads to unsatisfactory forecasting performance.

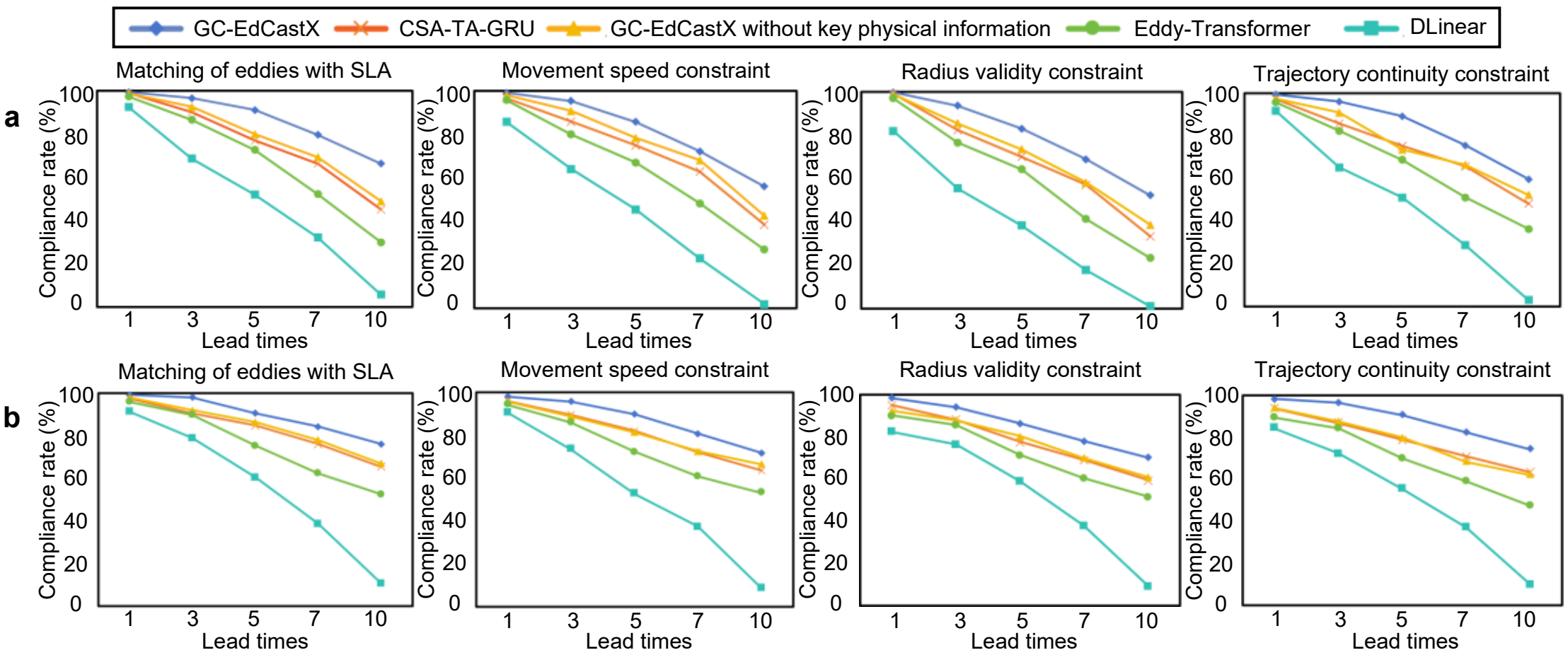

**Fig. 8.** Results of the physical consistency analysis. **a**, Analysis of physical consistency across different models on the global dataset. It can be observed that GC-EdCastX significantly outperforms other models. Moreover, this phenomenon becomes more pronounced with longer forecasting lead times, further demonstrating the effectiveness of the proposed physical information. **b**, Analysis of physical consistency across different models on the SCS+WP dataset. Although the performance on the regional dataset is not as significant as on the global dataset, the physical information still effectively ensures the model's performance.

## Discussion

We find that the main reason existing deep learning models are difficult to apply effectively to global eddy forecasting is that they cannot adequately model the spatial-temporal heterogeneity of eddies across different ocean regions and time periods. To address this scientific challenge, we propose **GC-EdCastX**, a physics-informed deep learning model. At the data level, it introduces general physical equations to construct temporal features and uses eddy-related geographical factors to build background information, aiming to model the heterogeneity arising from the Earth’s dynamic evolution while providing physical constraints. At the model level, it incorporates reversible adaptive normalization and multi-scale modeling to achieve the separation and fusion of heterogeneity. In this way, it enables a more complete representation of spatial-temporal heterogeneity and the forecasting of the movements and states of global mesoscale eddies.

Compared with existing baselines, GC-EdCastX obtains satisfactory forecasting results on global datasets and achieves state-of-the-art performance across all settings. It demonstrates an approximately 57% improvement in trajectory forecasting and more than a 10% improvement in other eddy-related parameters. In addition, integrating physical information and the proposed key components enables GC-EdCastX to reduce the trajectory forecasting errors (MGD) from 8.46 km to 3.59 km and the radius forecasting errors (MAE) from 15.42 km to 13.76 km, thereby validating its superiority.

Meanwhile, extensive experiments are conducted to evaluate the contribution of each type of physical information. For the background information, SLA and flow fields significantly affect the results by influencing the dynamic characteristics and movements of eddies. Temporal features such as kinetic energy, vorticity, and deflection angle, which are closely associated with eddy parameters, exert the greatest impact. The introduction of multi-scale sampling and reversible adaptive normalization in the model structure also significantly reduces forecasting errors, as they achieve heterogeneity separation and fusion at the model level, providing strong support for accurate global eddy forecasting.

In addition, incorporating the proposed physical information into classic regional eddy forecasting models, such as EddyTPNet and Eddy-Transformer, significantly reduces their forecasting errors (by up to 45% for trajectory forecasting). This further validates the groundbreaking significance of spatial-temporal heterogeneity in global mesoscale eddy forecasting and demonstrates that the physical information introduced at both the model and data levels in this paper can serve as a breakthrough approach to addressing heterogeneity.

In practice, GC-EdCastX can simultaneously and accurately predict the temperature, radius, sea level anomaly, and trajectory of mesoscale eddies. These parameters reflect the transport of heat and energy in the ocean and influence the evolution of marine ecosystems. Fully leveraging these forecasting results enables timely ecological intervention and management. Meanwhile, we further conducted a physical consistency analysis, mainly to investigate whether the forecasting results of the proposed model comply with physical laws in some key parameters. The experimental results show that the introduced physical information is crucial for ensuring physical consistency, and its effect becomes more pronounced as the forecasting lead time increases. This helps ensure that the predicted eddy trajectories and radius evolution avoid violating physical laws as much as possible.

However, several limitations remain to be addressed. First, the current framework does not explicitly account for interactions among different eddies or incorporate subsurface oceanic features, such as salinity and density, which may provide additional information about the three-dimensional dynamics of mesoscale eddies. Future work will investigate the influence of these factors on global eddy forecasting. Moreover, although GC-EdCastX effectively captures spatial-temporal heterogeneity through physics-informed modeling, it primarily focuses on deterministic forecasting and does not explicitly characterize the uncertainty associated with future eddy evolution. To address this limitation, we will explore the integration of generative models, particularly diffusion models, into the proposed physics-informed forecasting framework. By learning the conditional distributions of future eddy states, diffusion models could capture diverse evolution patterns under different oceanic conditions and generate multiple physically plausible forecasting scenarios. Furthermore, incorporating spatial-temporal physical knowledge and physical constraints into the diffusion process may improve the physical consistency and reliability of generated forecasts, particularly over longer forecasting horizons. Such an extension could provide a promising direction for further addressing spatial-temporal heterogeneity while enabling uncertainty-aware global mesoscale eddy forecasting. Finally, we will explore the integration of the proposed framework with practical marine management applications to support the sustainable development of marine ecosystems.

# Materials and Methods

## Dataset

This section uses the global dataset to conduct experiments. **The Global dataset** is sourced from the open-access global eddy tracking platform[15]. This paper utilizes data collected from 1993 to 2019, consisting of 128930 eddies with lifecycles exceeding 25 days. **The Regional Dataset** is collected from 1993 to 2022, consisting of 7323 eddies with lifecycles exceeding 25 days. The sampling interval for each eddy is 1 day. The original dataset consists of eddy trajectories and a set of temporal features. Building upon this, we enriched it with additional temporal features and background information. Before modeling, it is necessary to clean and filter the eddies to prevent false eddies in the original dataset from affecting model training and testing, as shown in **Supplementary A**. The basic statistics for these two datasets are also provided here.

## Spatial-Temporal Physical Knowledge

In this paper, combining the historical states of eddies with the spatial-temporal physical knowledge to construct temporal features and the background information is crucial for eddy forecasting. As shown in **Fig. 9,** the main components of the temporal features and background information are as follows:

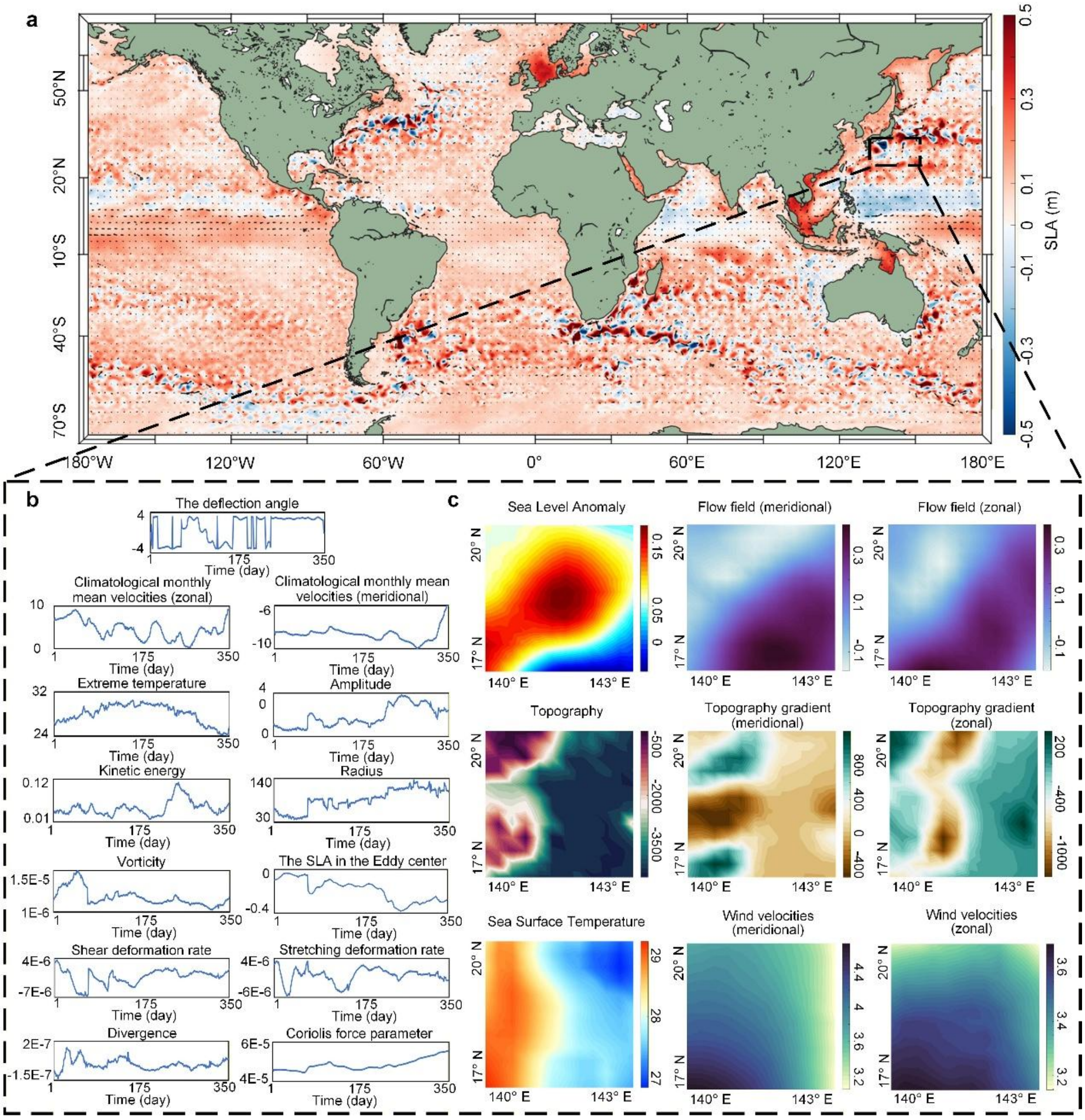

**Fig. 9.** Cases of temporal features and background information. **a,** The global SLA distribution. This paper selects a representative eddy case from the Kuroshio region, where sea level anomalies (SLA) are pronounced, and presents its temporal characteristics and background information. **b,** The temporal features refer to multiple one-dimensional data that change over time. This case shows the changes over time of all the temporal features of a long-lived eddy (350 days). **c,** The background information refers to the various geographical factors that affect the movement of eddies, mainly consisting of multiple two-dimensional remote sensing data. A visual heat map of each background information is provided to facilitate understanding of its distribution.

**Temporal features** consist of two components: the eddy historical states provided in the dataset and the physical parameters derived from eddy historical states. All the temporal features are represented as one-dimensional time series. They include the following items:

**(1) The date** represents the year, month, and day information corresponding to each eddy sample.

**(2) Extreme temperature** represents the maximum or minimum temperature inside the eddy, and it is generally determined by whether the eddy is an anticyclonic eddy or a cyclonic eddy.

**(3) The SLA at the eddy center** refers to the deviation of the sea surface height at the center of a mesoscale eddy from the long-term average sea surface height (reference surface).

**(4) Radius** is the equivalent radius obtained by calculating a circle with the same area as the identified eddy. It differs from the eddy boundary, which corresponds to the actual SLA contour.

**(5) Climatological monthly mean velocities** represent the 27-year average sea surface zonal and meridional velocities at the eddy center in each month.

**(6) Amplitude** is defined as the absolute difference in SLA values between the eddy center and the eddy boundary. It characterizes the peak intensity of SLA disturbance caused by the eddy.

**(7) Kinetic energy** is a crucial indicator for measuring the intensity of mesoscale eddies. It is a fundamental physical quantity for analyzing the dynamics of eddies.

$$x_{KE} = \frac{(u^2+v^2)}{2} \tag{1}$$

where, $u$ and $v$ represent the sea surface zonal and meridional geostrophic velocity, respectively. The geostrophic velocities are derived from SLA according to geostrophic balance[40].

**(8) Vorticity** is an important physical quantity that describes the degree of rotational movement of a fluid. It is used to characterize the rotational nature of fluid flow, especially in eddy structures.

$$x_{Vor} = \frac{\partial v}{\partial k} - \frac{\partial u}{\partial l} \tag{2}$$

where, $\partial k$ and $\partial l$ represent the partial derivative along the zonal direction and the meridional direction, respectively.

**(9) Shear strain rate** is a measure of the eddy deformation rate determined by the transverse velocity shear.

$$x_{SS} = \frac{\partial v}{\partial k} + \frac{\partial u}{\partial l} \tag{3}$$

**(10) Normal strain rate** is a measure of eddy stretching rate determined by the velocity

gradient along the velocity direction. Shear and normal strain rates characterize the changes of the eddy shape and are associated with the dissipation of eddy energy.

$$x_{NS} = \frac{\partial u}{\partial k} - \frac{\partial v}{\partial l} \tag{4}$$

**(11) Divergence** is a dynamic quantity that reflects the horizontal dispersion or contraction of water bodies within an eddy region. It is commonly used to analyze the driving effect of the eddy on vertical movement.

$$x_{Div} = \frac{\partial u}{\partial k} + \frac{\partial v}{\partial l} \tag{5}$$

**(12) The Coriolis parameter** is a measure of the effect of the Earth's rotation on moving objects. It can influence key elements such as the rotation direction and propagation speed of eddies.

**(13) The deflection angle of the eddy center’s trajectory on the previous day** is defined as the angle between the eddy’s movement direction and its direction during the previous day.

$$x_{DA} = \arctan \frac{\Delta x_{lat}}{\Delta x_{lon}} \tag{6}$$

where, $\Delta x_{lat}$ and $\Delta x_{lon}$ represent the variation ranges of latitude and longitude, respectively.

**The background information** directly impacts the eddy’s properties, propagation, and evolution, providing dynamic constraints at different spatial scales that regulate its movement, velocity, and lifetime. It includes the following items:

**(1) SST** determines the density structure, thermodynamic state, and dynamic equilibrium of the ocean, and these factors collectively influence the formation and propagation**.**

**(2) SLA** refers to the sea surface height anomalies relative to the average sea surface height. It can directly reflect the movement of mesoscale eddies.

**(3) Flow field (in both zonal and meridional)** typically refers to the dynamic environment in which the eddy exists. The speed and direction of the flow field directly influence the propagation path of the eddy.

**(4) Topography**, such as seamounts, ridges, continental shelf slopes, and islands, can also have a significant impact on the trajectory of oceanic eddies. The seafloor topography can alter the eddy’s momentum balance, causing it to deflect or deform.

**(5) Topography gradient (in both zonal and meridional)** refers to the steepness of changes in the seafloor terrain. This gradient can guide mesoscale eddies to move along isobaths.

**(6) Wind velocities (in both zonal and meridional)** plays a significant role in regulating the trajectory of the eddy. Wind stress transfers energy to the ocean surface through the surface wind-driven effect, influencing the propagation path and intensity of the eddy.

## Overall Modeling Steps

As shown in **Fig. 10**, GC-EdCastX’s inputs consist of background information and temporal features. Its outputs are trajectory, temperature, radius, and SLA. The main modeling steps are as follows:

Step I: Based on the historical states of eddies (such as trajectory and radius) and general physical formulas, a series of temporal features is computed. Then, using the eddy’s historical trajectory and its center locations, background information with a resolution of $0.25°$ and the spatial extent of $3°×3°$ in latitude and longitude is extracted.

Step II: Based on the historical observations of the temporal features $X_{fea}$ and timestamp information, Reversible Adaptive Normalization can obtain $\mu_{input}$ and $\sigma_{input}$, which are used to normalize $X_{fea}$ and obtain $X_{fea}^{AN}$. Besides, Reversible Adaptive Normalization can also obtain $\mu_{out}$ and $\sigma_{out}$, which are used to de-normalize forecasting results.

Step III: Based on the Background Encoder and Cross Attention, $X_{fea}^{AN}$ and $X_{back}$ are fused. $X_{all}$, which contains both temporal and background information, is obtained. The additional information can serve as physical knowledge to provide constraints for eddy forecasting.

Step IV: $X_{all}$ is passed to the Multi-Scale Transformer. It integrates multi-scale sampling and three temporal variable attention blocks to fully capture temporal dependencies and inter-variable correlations, thereby obtaining accurate forecasting results $Y_{all}$.

Step V: Based on $\mu_{out}$ and $\sigma_{out}$, we perform de-normalization on $Y_{all}$ and select the target features (trajectory, extreme temperature, radius, and SLA) to obtain the final forecasting results $Y_{pre}$.

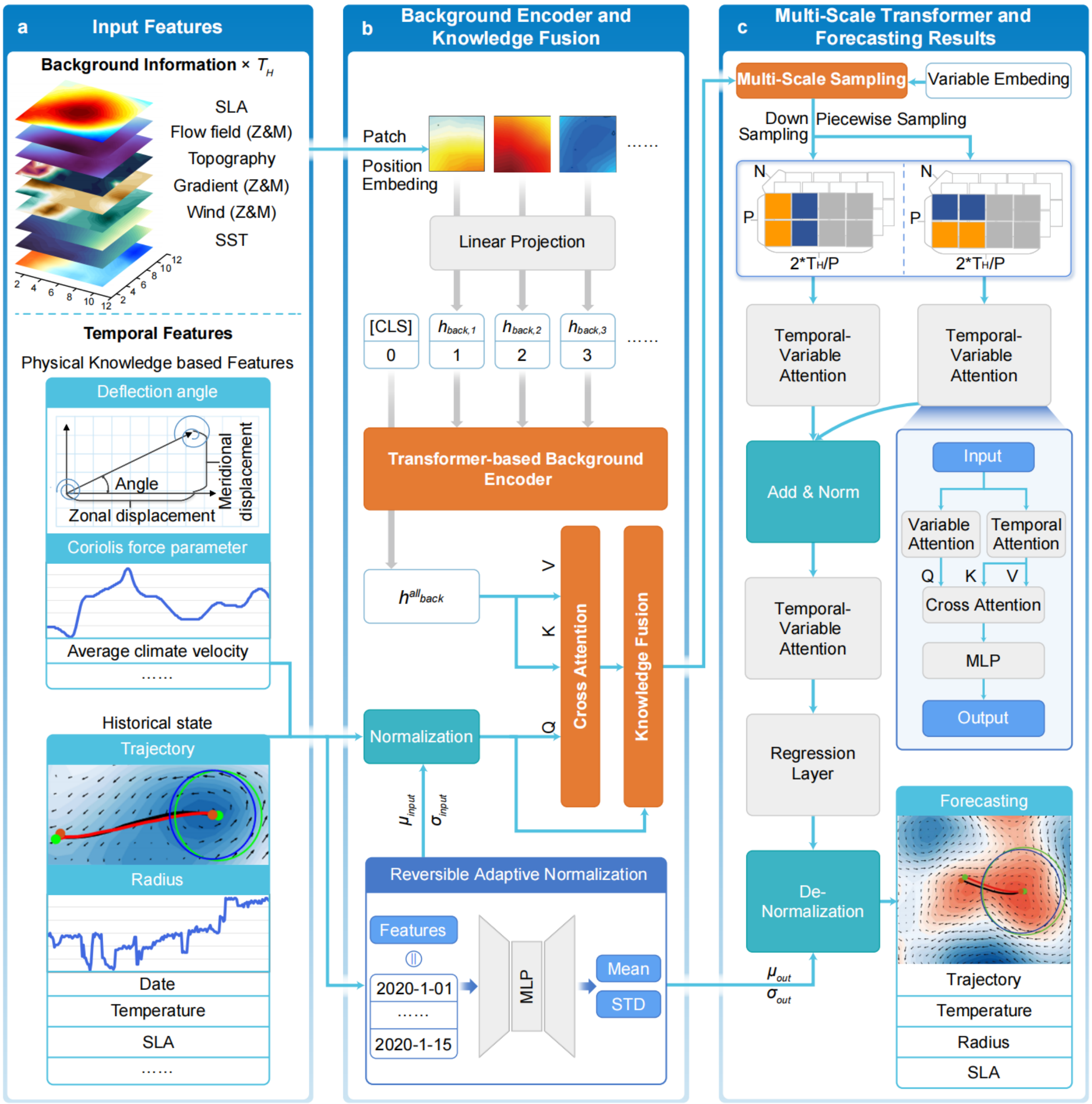

**Fig. 10.** The main framework and key details of GC-EdCastX. **a,** Its inputs consist of background information and temporal features. Its outputs are trajectory, temperature, radius, and SLA. **b,** Adaptive Normalization is used to mitigate heterogeneity between different eddies. Background Encoder and cross-attention are used to achieve knowledge fusion. **c,** Multi-Scale Transformer is used to generate the final forecasting results.

## Reversible Adaptive Normalization

Due to factors such as seasonal variations and different ocean regions, heterogeneity commonly exists among different eddies. In addition, since ocean conditions change over time, heterogeneity also occurs along the temporal dimension of each eddy. Effectively adapting to heterogeneity is crucial for ensuring the forecasting performance and generalization ability of the model. To this end, this paper proposes a reversible adaptive instance-level normalization method that incorporates timestamp information. It utilizes neural networks to learn normalization and de-normalization parameters for each sample, thereby fully modeling the heterogeneity. The main modeling steps are shown as follows:

Step I: Give the historical observations of temporal features $X_{fea} \in \mathrm{R}^{T_H \times N}$, compute the mean $\mu \in \mathrm{R}^{1 \times N}$ and standard deviation $\sigma \in \mathrm{R}^{1 \times N}$. Then perform duplication and dimensional expansion to obtain $\mu \in \mathrm{R}^{T_H \times N}$ and $\sigma \in \mathrm{R}^{T_H \times N}$.

Step II: Based on the $\mu \in \mathrm{R}^{T_H \times N}$, $\sigma \in \mathrm{R}^{T_H \times N}$, and the timestamp information ($T_{in}^{DiM} \in \mathrm{R}^{T_H \times N}$ and $T_{in}^{MiY} \in \mathrm{R}^{T_H \times N}$) of the historical observations of temporal features, the proposed model uses MLP to obtain the learnable mean $\mu_{input} \in \mathrm{R}^{T_H \times N}$ and standard deviation $\sigma_{input} \in \mathrm{R}^{T_H \times N}$ used for normalizing the $X_{fea} \in \mathrm{R}^{T_H \times N}$.

$$\mu_{input} = \mathrm{MLP}(\mathrm{Concat}(\mu \,||\, T_{in}{}^{DiM} \,||\, T_{in}{}^{MiY})) \tag{7}$$

$$\sigma_{input} = \mathrm{MLP}(\mathrm{Concat}(\sigma \,||\, T_{in}{}^{DiM} \,||\, T_{in}{}^{MiY})) \tag{8}$$

$$X_{fea}^{AN} = \frac{(X_{fea} - \mu_{input})}{\sigma_{input}} \tag{9}$$

where, $\mathrm{Concat}(\cdot)$ represents the concatenation of several tensors. $T_{in}^{DiM} \in \mathrm{R}^{T_H \times N}$ and $T_{in}^{MiY} \in \mathrm{R}^{T_H \times N}$ represent the timestamp information “day in month” and “month in year”, respectively.

Step III: Before obtaining the mean and standard deviation for de-normalization, the proposed model needs to perform dimension alignment. To this end, based on the MLP, $\mu_{input} \in \mathrm{R}^{T_H \times N}$ and $\sigma_{input} \in \mathrm{R}^{T_H \times N}$ are mapped to $\mu_{in2out} \in \mathrm{R}^{T_F \times N}$ and $\sigma_{in2out} \in \mathrm{R}^{T_F \times N}$, respectively.

$$\mu_{in2out} = \mathrm{MLP}(\mu_{input}) \tag{10}$$

$$\sigma_{in2out} = \mathrm{MLP}(\sigma_{input}) \tag{11}$$

Step IV: Based on the MLP, $\mu_{in2out} \in \mathrm{R}^{T_F \times N}$, $\sigma_{in2out} \in \mathrm{R}^{T_F \times N}$, and the timestamp information $T_{out}{}^{DiM} \in \mathrm{R}^{T_F \times N}$ and $T_{out}{}^{MiY} \in \mathrm{R}^{T_F \times N}$ of the future values of temporal features, the proposed model obtains the learnable mean and standard deviation used for de-normalizing the forecasting results.

$$\mu_{out} = \mathrm{MLP}(\mathrm{Concat}(\mu_{in2out} \,||\, T_{out}{}^{DiM} \,||\, T_{out}{}^{MiY})) \tag{12}$$

$$\sigma_{out} = \mathrm{MLP}(\mathrm{Concat}(\sigma_{in2out} \,||\, T_{out}{}^{DiM} \,||\, T_{out}{}^{MiY})) \tag{13}$$

## Background Encoder

The background contains rich physical information and constraints within the eddy-active ocean regions. Therefore, effectively extracting background information and integrating it with temporal features is crucial for accurate eddy forecasting. To this end, this paper proposes a Vision Transformer-based Background Encoder to comprehensively extract background information. Then, based on cross-attention, the extracted background information is effectively fused with the temporal features. The main modeling steps are shown as follows:

Step I: For each time slice $x^{i}{}_{back} \in \mathrm{R}^{C \times H \times W}$ in $X_{back} \in \mathrm{R}^{T_H \times C \times H \times W}$, the proposed model first flattens it into a 2D tensor. Then, by combining the MLP, relative positional encoding $E_{RP} \in \mathrm{R}^{1 \times (H*W)}$, absolute positional encoding $E_{AP} \in \mathrm{R}^{2 \times (H*W)}$, and a [CLS] token $E_{CLS} \in \mathrm{R}^{(C+2) \times 1}$, the $x^i{}_{back}$ is mapped into a hidden representation $h^i{}_{back} \in \mathrm{R}^{C_h \times (H \cdot W+1)}$.

$$h^i{}_{back} = \mathrm{MLP}(\mathrm{Concat}(x^i_{back} \,\|\, E_{RP} \,\|\, E_{AP} \,\|\, E_{CLS})) \tag{14}$$

where, $E_{RP} \in \mathrm{R}^{1 \times (H \cdot W)}$ and $E_{CLS} \in \mathrm{R}^{(C+2) \times 1}$ are learnable parameter matrices. $E_{AP} \in \mathrm{R}^{2 \times (H \cdot W)}$ uses the longitude and latitude of the eddy center as the absolute position encoding.

Step II: Based on the Transformer encoder, the proposed model fully exploits $h^i{}_{back}$ to comprehensively capture background information.

$$h^i_{back,att} = F_{BN}\left(\mathrm{softmax}(\frac{W_Q h^i_{back} \cdot (W_K h^i_{back})^{Tran}}{\sqrt{d_k}})W_v h^i_{back} + h^i_{back}\right) \tag{15}$$

$$h^i_{back,trans} = F_{BN}\left(\mathrm{MLP}(h^i_{back,att}) + h^i_{back,att}\right) \tag{16}$$

where, $F_{BN}(\cdot)$ is the batch normalization. $\sqrt{d_k}$ is used to enhance the generalization of the self-attention. $W$ is the weight coefficient.

Step III: Each token in $h^i_{back,trans}$, after being processed by the Transformer encoder, contains sufficient global background information. To ensure the generalization, we use the [CLS] token as the representation of the background information.

Step IV: The background information over $T_H$ time steps is all modeled based on the aforementioned steps. We can obtain $T_H$ [CLS] tokens, which are concatenated and used as auxiliary features $h^{all}{}_{back} \in \mathrm{R}^{T_H \times C_h}$ to be passed to the normalized temporal features $X^{AN}_{fea} \in \mathrm{R}^{T_H \times N}$.

Step V: Based on cross-attention, the proposed model effectively fuses the normalized temporal features $X^{AN}_{fea} \in \mathrm{R}^{T_H \times N}$ with the background information $h^{all}{}_{back} \in \mathrm{R}^{T_H \times C_h}$ to obtain $X_{all} \in \mathrm{R}^{T_H \times N}$, which is passed into the multi-scale Transformer to generate the forecasting results.

$$X^{back}_{all} = F_{LN}\left(\mathrm{softmax}(\frac{W_Q X^{AN}_{fea} \cdot (W_K h^{all}{}_{back})^{Tran}}{\sqrt{d_k}})W_v h^{all}{}_{back} + X^{AN}_{fea}\right) \tag{17}$$

$$X^{fea}_{all} = F_{LN}\left(\mathrm{softmax}(\frac{W_Q h^{all}{}_{back} \cdot (W_K X^{AN}_{fea})^{Tran}}{\sqrt{d_k}})W_v X^{AN}_{fea} + X^{AN}_{fea}\right) \tag{18}$$

$$X_{all} = F_{LN}\left(X^{back}_{all} + X^{fea}_{all}\right) \tag{19}$$

where, $F_{LN}(\cdot)$ is the layer normalization. $\mathrm{softmax}(\cdot)$ is the activation function.

## Multi-Scale Transformer

After fully integrating the temporal features with background information, it is essential to thoroughly capture the temporal dependencies and inter-variable correlations of the temporal features to achieve accurate forecasting. To this end, Multi-Scale Transformer is proposed, which comprises the multi-scale sampling block, the variable embedding, and the temporal-variable attention block.

The multi-scale sampling block uses down-sampling and piecewise sampling to process the $X_{all} \in \mathrm{R}^{T_H \times N}$ into two 3D tensors, which can help the model extract temporal dependencies from global and local perspectives.

Variable embedding helps the model define implicit inter-variable correlations by concatenating a learnable parameterized matrix to each variable.

The temporal-variable attention block effectively captures and integrates temporal dependencies and inter-variable correlations, enabling high-precision mesoscale eddy forecasting. The temporal-variable attention block contains temporal attention, variable attention, and cross attention. Temporal attention and variable attention are used to mine temporal dependencies and inter-variable correlations, respectively. Cross attention is used to fuse the above information.

The main modeling steps are shown as follows:

Step I: Firstly, down-sampling and piecewise sampling are used to process $X_{all} \in \mathrm{R}^{T_H \times N}$, respectively, and then concatenate them with variable embeddings $E_{ve} \in \mathrm{R}^{T_H \times N}$ to obtain $X_{ds} \in \mathrm{R}^{\frac{2T_H}{P} \times P \times N}$ and $X_{ps} \in \mathrm{R}^{\frac{2T_H}{P} \times P \times N}$, which reflect global and local information of temporal dependencies, respectively. $P$ is the number of subsequences. $E_{ve} \in \mathrm{R}^{T_H \times N}$ is a learnable parameter matrix.

Step II: For the tensor $X_{ds} \in \mathrm{R}^{\frac{2T_H}{P} \times P \times N}$ processed by down-sampling and variable embedding, we use the temporal-variable attention block to mine its temporal dependencies and inter-variable correlations, and obtain the $X_{ds}^{tva} \in \mathrm{R}^{\frac{2T_H}{P} \times N}$.

$$X_{ds}^{ta} = F_{LN}\left(\mathrm{softmax}(\frac{W_Q X_{ds} \cdot (W_K X_{ds})^{Tran}}{\sqrt{d_k}})W_v X_{ds} + X_{ds}\right) \tag{20}$$

$$X_{ds}^{va} = \mathrm{softmax}(\frac{W_Q X_{ds} \cdot (W_K X_{ds})^{Tran}}{\sqrt{d_k}})W_v X_{ds} \tag{21}$$

$$X_{ds}^{tva} = FC\left(F_{LN}\left(\mathrm{softmax}(\frac{W_Q X_{ds}^{va} \cdot (W_K X_{ds}^{ta})^{Tran}}{\sqrt{d_k}})W_v X_{ds}^{ta} + X_{ds}^{ta}\right)\right) \tag{22}$$

where, $FC(\cdot)$ is the feedforward layer.

Step III: For the tensor $X_{ps} \in \mathrm{R}^{\frac{2T_H}{P} \times P \times N}$ processed by piecewise sampling and variable embedding, we also use the temporal-variable attention block to mine its temporal dependencies and inter-variable correlations, and obtain the $X_{ps}^{tva} \in \mathrm{R}^{\frac{2T_H}{P} \times N}$. Subsequently, $X_{ds}^{tva} \in \mathrm{R}^{\frac{2T_H}{P} \times N}$ and $X_{ps}^{tva} \in \mathrm{R}^{\frac{2T_H}{P} \times N}$ are fused using addition and layer normalization to obtain $X_{all}^{tva} \in \mathrm{R}^{\frac{2T_H}{P} \times N}$, which is forwarded to the decoder.

$$X_{all}^{tva} = F_{LN}\left(X_{ds}^{tva} + X_{ps}^{tva}\right) \tag{23}$$

Step IV: Based on the temporal-variable attention block and MLP, the proposed model can obtain the forecasting results $Y_{all} \in \mathrm{R}^{T_F \times N}$ of the Multi-Scale Transformer.

$$X_{all}^{ta} = F_{LN}\left(\text{softmax}(\frac{W_Q X_{all}^{tva} \cdot (W_K X_{all}^{tva})^{Tran}}{\sqrt{d_k}})W_v X_{all}^{tva} + X_{all}^{tva}\right) \tag{24}$$

$$X_{all}^{va} = \text{softmax}(\frac{W_Q X_{all}^{tva} \cdot (W_K X_{all}^{tva})^{Tran}}{\sqrt{d_k}})W_v X_{all}^{tva} \tag{25}$$

$$Y_{all} = \text{MLP}\left(F_{LN}\left(\text{softmax}(\frac{W_Q X_{all}^{va} \cdot (W_K X_{all}^{ta})^{Tran}}{\sqrt{d_k}})W_v X_{all}^{ta} + X_{all}^{ta}\right)\right) \tag{26}$$

Step V: the proposed model performs de-normalization on $Y_{all} \in \mathrm{R}^{T_F \times N}$ and selects the target features (trajectory, extreme temperature, radius, and SLA) to obtain the final forecasting results $Y_{pre} \in \mathrm{R}^{T_F \times N_{pre}}$.

$$Y_{pre} = Y_{all} \cdot \sigma_{out} + \mu_{out} \tag{27}$$

## Loss Function

The loss function directly affects the training effectiveness and predictive performance of the model. On the one hand, this study aims to ensure the predictive performance of GC-EdCastX, and on the other hand, it seeks to prevent Adaptive Normalization from producing excessively biased means and standard deviations that could exacerbate heterogeneity. Therefore, two loss functions are designed in this paper: one to guarantee the forecasting performance of GC-EdCastX, and the other to ensure the stability of Adaptive Normalization.

GC-EdCastX mainly adopts the MAE as the loss function for training, which can be expressed as follows:

$$L_{mae} = \frac{1}{N_B}\sum_{n=1}^{N_B}\left((\sum_{t=1}^{T_F}\left|Y_{true}^{n}(t) - Y_{pre}^{n}(t)\right|) / T_F\right) \tag{28}$$

where, $N_B$ is the number of samples.

Adaptive Normalization likewise employs Mean Absolute Error (MAE) as its loss function. However, it requires computing the loss separately for both the input features and the forecasting results. Formally, this can be expressed as:

$$L_{input} = \frac{1}{2N_B}\left(\sum_{n=1}^{N_B}|\mu_{input}(n) - \mu_{input}^{true}(n)| + \sum_{n=1}^{N_B}|\sigma_{input}(n) - \sigma_{input}^{true}(n)|\right) \tag{29}$$

$$L_{out} = \frac{1}{2N_B}\left(\sum_{n=1}^{N_B}|\mu_{out}(n) - \mu_{out}^{true}(n)| + \sum_{n=1}^{N_B}|\sigma_{out}(n) - \sigma_{out}^{true}(n)|\right) \tag{30}$$

where, $\mu_{input}^{true}$ and $\mu_{out}^{true}$ respectively represent the mean values of the input features and the forecasting results. $\sigma_{input}^{true}$ and $\sigma_{out}^{true}$ respectively represent the standard deviation of the input features and the forecasting results.

Considering that the loss for training Adaptive Normalization becomes stable after a certain number of epochs, this study adopts a multi-stage training strategy to adjust the loss function accordingly.

$$L_{final} = \begin{cases} L_{mae} + L_{input} + L_{out} & (\text{if } epoch \le epoch_{Thre}) \\ L_{mae} & (\text{else}) \end{cases} \tag{31}$$

where, $epoch_{Thre}$ represents the threshold, which is usually a positive integer.

### Metrics

This paper uses MAE (Mean Absolute Error) and MGD (Mean Geodetic Distance) as metrics for time series forecasting and trajectory forecasting, respectively. MGD can measure the positional difference between the actual trajectory and the predicted trajectory, that is, the distance between them (Unit is km). MAE is used to measure the numerical differences between the actual radius, SLA, and temperature of the eddy and their corresponding predicted values (with units of km, cm, and ℃, respectively). The calculation formulas of these metrics are shown as follows[41-44]:

$$\text{MAE} = (\sum_{t=1}^{T_F} \left| Y_{true}(t) - Y_{pre}(t) \right|) / T_F \tag{32}$$

$$\text{MGD} = \arctan\left( \frac{\sqrt{\left(\cos Y_{pre}^{lat} \sin \Delta Y^{lon}\right)^2 + \cos Y_{pre}^{lat} \sin Y_{true}^{lat} - \sin Y_{pre}^{lat} \cos Y_{true}^{lat} \cos \Delta Y^{lon}}}{\sin Y_{pre}^{lat} \sin Y_{true}^{lat} + \cos Y_{pre}^{lat} \cos Y_{true}^{lat} \cos \Delta Y^{lon}} \right) \cdot R \tag{33}$$

where, $Y_{true}(t)$ represents actual data. $Y_{pre}(t)$ represents the forecasting data. $T_F$ represents the future length. $Y^{lon}$ and $Y^{lat}$ denote longitude and latitude, respectively. $\Delta Y^{lon}$ represents the longitude difference between the forecasting data and the actual data. $R$ denotes the Earth’s radius.

## Data availability

This paper primarily uses a set of publicly available datasets to construct eddy parameters and background fields, including the following data sources:

Altimeter and flow field datasets are obtained from CMEMS (https://marine.copernicus.eu/).

The sea temperature dataset is obtained from OISST (https://www.ncei.noaa.gov/products/optimum-interpolation-sst).

The topography dataset is obtained from NCEI (https://www.ncei.noaa.gov/).

The sea level anomaly dataset is obtained from this link (https://data.marine.copernicus.eu/product/SEALEVEL_GLO_PHY_L4_NRT_008_046/download).

Wind field data is obtained from ECMWF (https://www.ecmwf.int/).

The global eddy dataset is obtained from this link (https://data.casearth.cn/dataset/6184d24d819aec4095ff4d7e?locale=zh).

## Code availability

Codes that were created in this study are available from the corresponding author or the first author upon reasonable request.

## Author contributions

**Chengqing Yu:** Conceptualization, Writing, Methodology. **Mingfang Miao:** Writing, Methodology, Data Curation. **Zeyu Ding**： Validation, Software, Visualization. **Zezhi Shao**： Methodology, Software. **Tangwen Qian**： Validation. **Bin Xu**： Methodology. **Zhongbin Sun**: Validation, Software. **Yongjun Xu**： Funding acquisition, Validation. **Fei Wang**： Conceptualization, Writing, Methodology. **Zhiwei Zhang**： Conceptualization, Resources, Methodology.

## Acknowledgments

This work was supported by NSFC (No. 62606511, 62372430, 62502505), the Postdoctoral Fellowship Program of CPSF under Grant Number GZC20260905 and GZC20241758, the Youth Innovation Promotion Association CAS (No. 2023112), and the NSFC (42222601, 42494881).

## Competing interests

The authors declare no competing interests.

# Supplementary Information

## Contents

# A Implementation Details

This section shows the main implementation details about the datasets and baselines.

## A.1 Dataset

The datasets used in this paper include the regional dataset (WP+SCS) and the Global dataset. **SCS+WP** is collected from CMEMS by combining features such as SLA detection and vorticity. The dataset spans the period from 1993 to 2022 and includes 7323 eddies from the South China Sea (SCS) and Western Pacific (WP), each with lifecycles exceeding 25 days. The sampling frequency for each eddy is 1 day. The experimental results of this regional dataset can be found in **Section E of the supporting information.**

**Supplementary Figure 1** illustrates the case of eddy selection. Specifically, the original dataset may contain some anomalous eddies, which are often caused by biases in the detection algorithm. Therefore, this paper filters the eddies based on several physical laws of the eddies. The specific screening criterion is that if, during the period from the 6th day after its appearance to the 11th day before its disappearance, an eddy has three consecutive days with the average vorticity $< 4 \times 10^{-6}$, the radius < 45 km, and the amplitude < 0.02 cm, then the eddy will be excluded. In addition, this paper fills in and interpolates the missing values in the dataset to ensure reliable training and validation of different models. **Supplementary Table 1** shows the basic statistics of the two datasets. Additionally, Training samples, Validation samples, and Test samples represent the number of samples obtained by applying a sliding window to each eddy after dividing the total number of eddies in an 8:1:1 ratio.

**Supplementary Figure 2** shows the global SLA distribution and the popular research sea regions for mesoscale Eddies. Current mainstream research on mesoscale eddies mainly focuses on three regions with significant sea level anomalies: the Gulf Stream, the Kuroshio Extension, and the Antarctic Circumpolar Current. The primary reason is that mesoscale eddies in the ocean are often closely associated with significant ocean currents, the boundaries of tropical and subtropical regions, and the global ocean circulation system. SLA can reflect the interaction between these eddies and large-scale circulation.

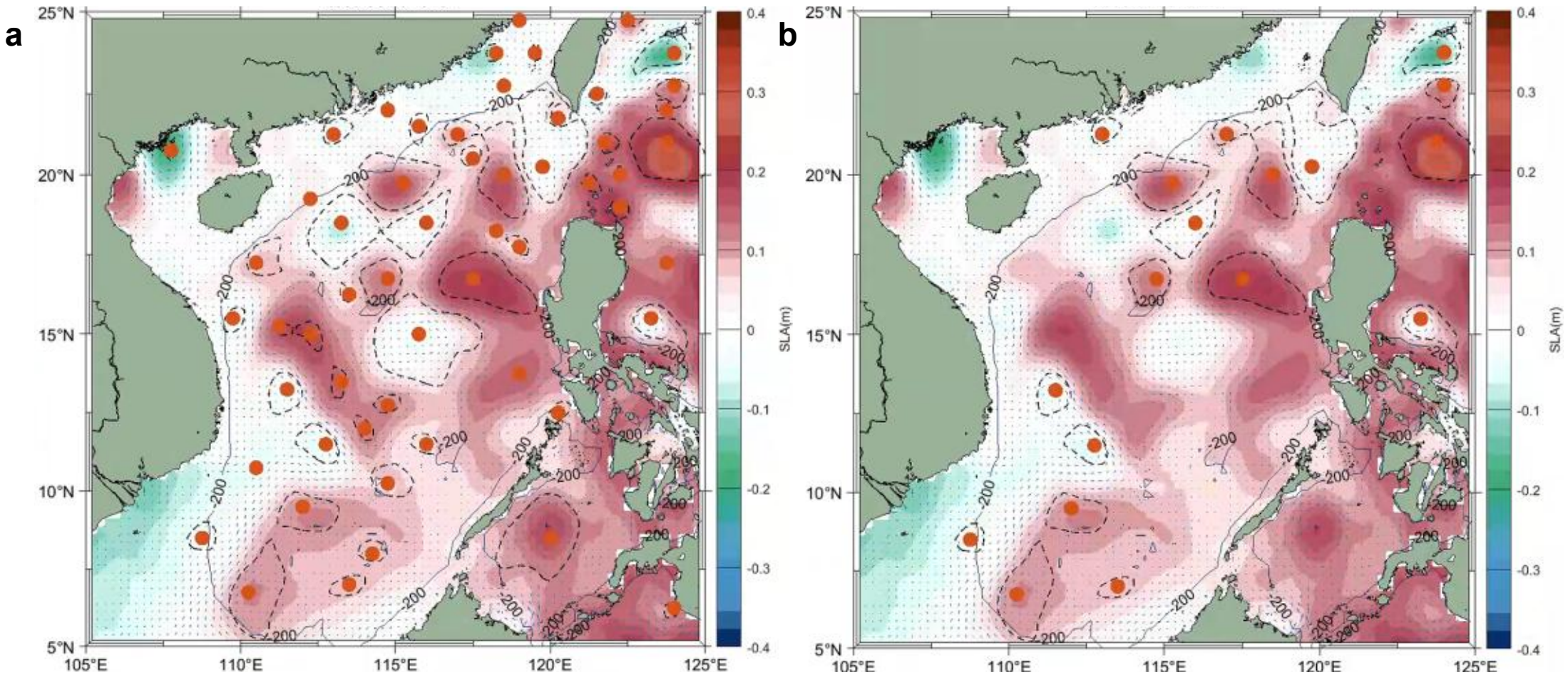

**Supplementary Figure 1:** Case diagram of eddy selection (South China Sea). **a,** All the positions of the eddies are recorded in the dataset. **b,** The normal eddies that have been retained after filtration.

**Supplementary Table 1:** The basic statistical information of different datasets

| Datasets | SCS+WP | Global |
| --- | --- | --- |
| The total number of eddies | 7323 | 128930 |
| Training samples | 197175 | 2328408 |
| Validation samples | 23858 | 288948 |
| Test samples | 25566 | 293325 |
| Lifecycles | 25~350 | 25~2160 |
| Time range | 1993~2022 | 1993~2019 |
| Granularity | 1 day | 1 day |

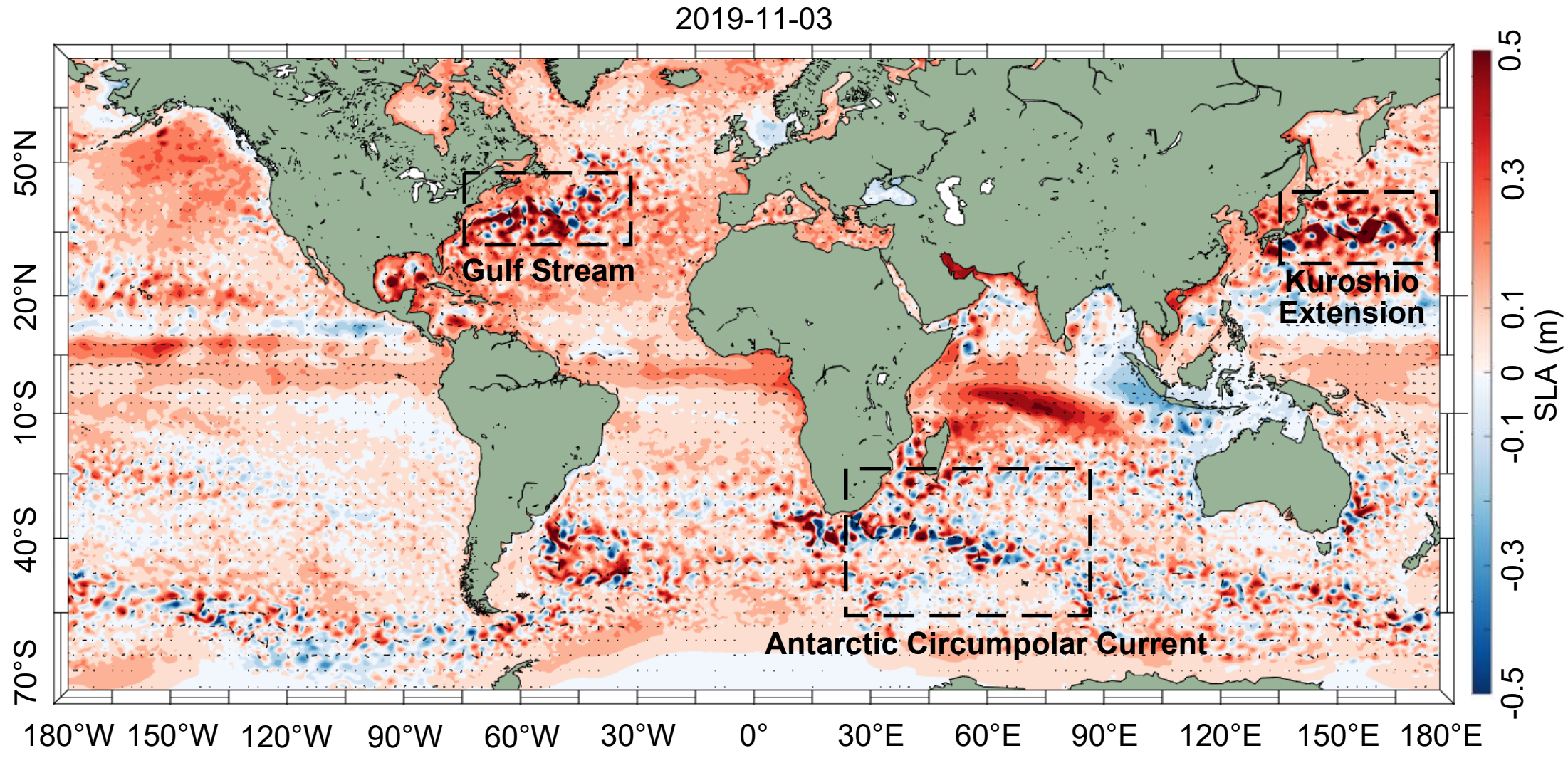

**Supplementary Figure 2.** The global SLA distribution and the popular research sea regions for mesoscale Eddies. Current mainstream research on mesoscale eddies mainly focuses on three regions with significant sea level anomalies: the Gulf Stream, the Kuroshio Extension, and the Antarctic Circumpolar Current. The primary reason is that mesoscale eddies in the ocean are often closely associated with significant ocean currents, the boundaries of tropical and subtropical regions, and the global ocean circulation system. SLA can reflect the interaction between these eddies and large-scale circulation.

## A.2 Baselines

The task of this paper is primarily to predict the future trajectory, temperature, radius, and SLA of eddies using background information and temporal features, which falls under the task of integrating multimodal information for time series forecasting. Therefore, the baselines selected in this paper include models from the eddy forecasting field as well as some commonly used baselines for time series forecasting.

To ensure fair experimentation, the open-source baselines are implemented using the original code, with optimal hyperparameters selected through grid search. The non-open-source baselines are reproduced based on the structure of the original paper, and their hyperparameters are determined through grid search and using similar task scenarios (e.g., eddy trajectory forecasting in the South China Sea), and applied to the task in this paper. The basic introduction of all baselines is shown as follows:

- **SVR:** As a classic machine learning algorithm, it fits the time series and achieves prediction by finding an optimal hyperplane.
- **VAR:** As a classic statistical model, it can establish the correlations between different time series.
- **LightGBM:** It is a classic ensemble learning model, based on the distributed gradient boosting framework using decision tree algorithms.
- **DLinear:** It combines trend-seasonal decomposition and multiple linear regression to achieve accurate time series forecasting.
- **STID:** It combines learnable spatial-temporal encoding with the MLP framework to ensure the model's forecasting performance.
- **Informer:** It designs the ProbSparse self-attention mechanism and the distillation operation to address the challenges of quadratic complexity in the standard Transformer.
- **Eddy-Transformer:** It combines variable attention, temporal embedding, and the Transformer framework to improve the model's forecasting performance.
- **EddyTPNet**: It combines LSTM, GRU, and self-attention to fully explore and integrate different temporal features, thereby accurately predicting the key features of the eddies.
- **MesoGRU:** It uses patches combined with PCA to extract background information and employs a moving average filter to extract temporal information. Then, by concatenating the above information, it uses two GRU layers to achieve high-accuracy forecasting.
- **CSA-TA-GRU:** It combines channel attention, spatial attention, and CNN to extract background information, and uses GRU and self-attention to extract temporal information, achieving high-accuracy forecasting.

## A.3 Schematic Diagrams of Several Components in GC-EdCastX

**Supplementary Figure 3** shows the basic principles of down-sampling and piecewise sampling. Down-sampling increases the time interval of the original time series by a factor of $P$, thereby generating $P$ sub-series. Piecewise sampling divides the original time series evenly into $P$ segments. Both of them need to concatenate the $P$ sub-series and obtain a 3D tensor.

**Supplementary Figure 4** shows the basic principles of the temporal-variable attention block. It consists of temporal attention, variable attention, and cross attention. Temporal attention mines the $\frac{2T_H}{P}$ dimension to capture temporal dependencies. Variable attention mines the $N$ dimension to analyze the dependencies among different temporal features. Cross attention enables the effective integration of temporal dependencies and inter-variable correlations.

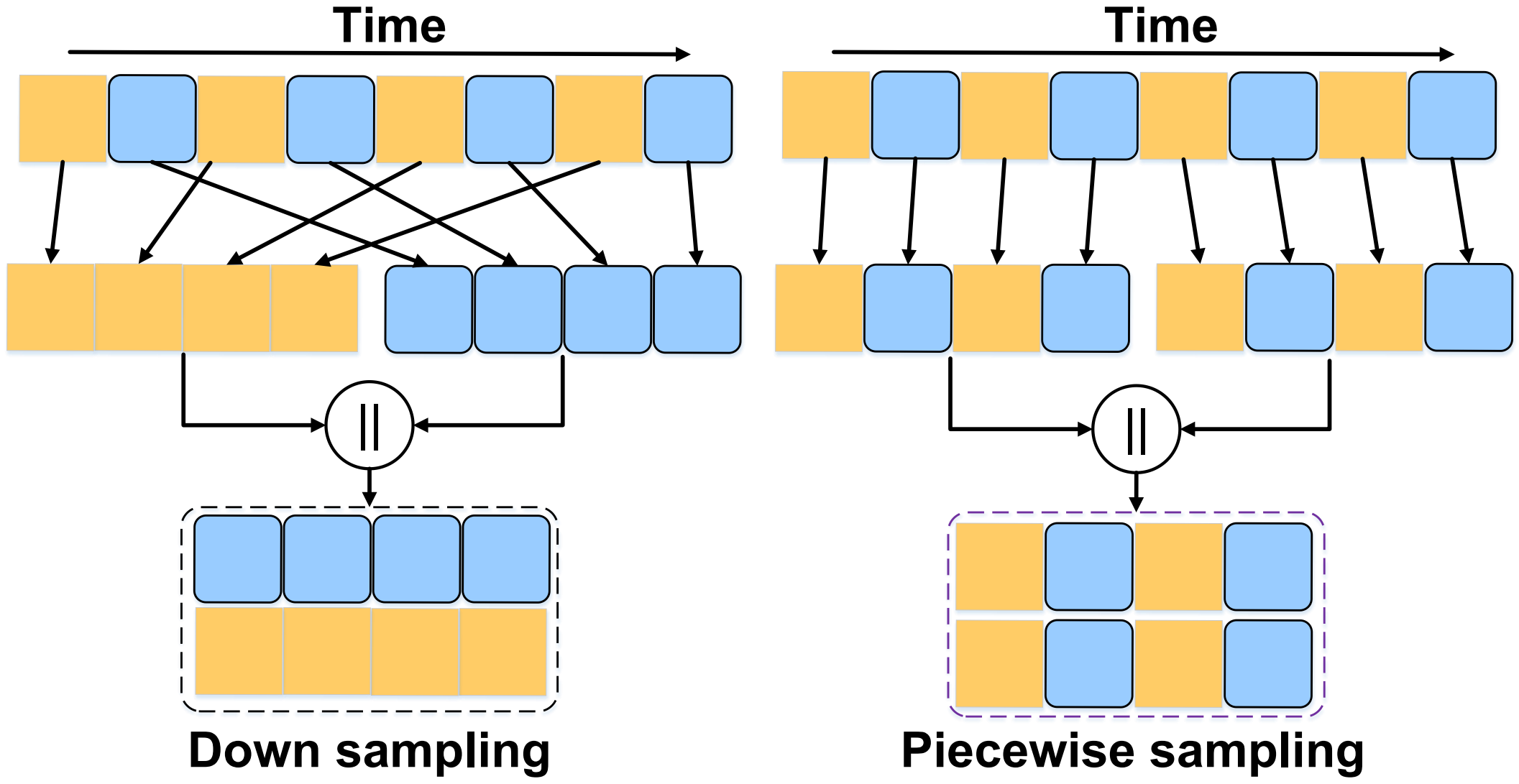

**Supplementary Figure 3:** The basic principles of down-sampling and piecewise sampling.

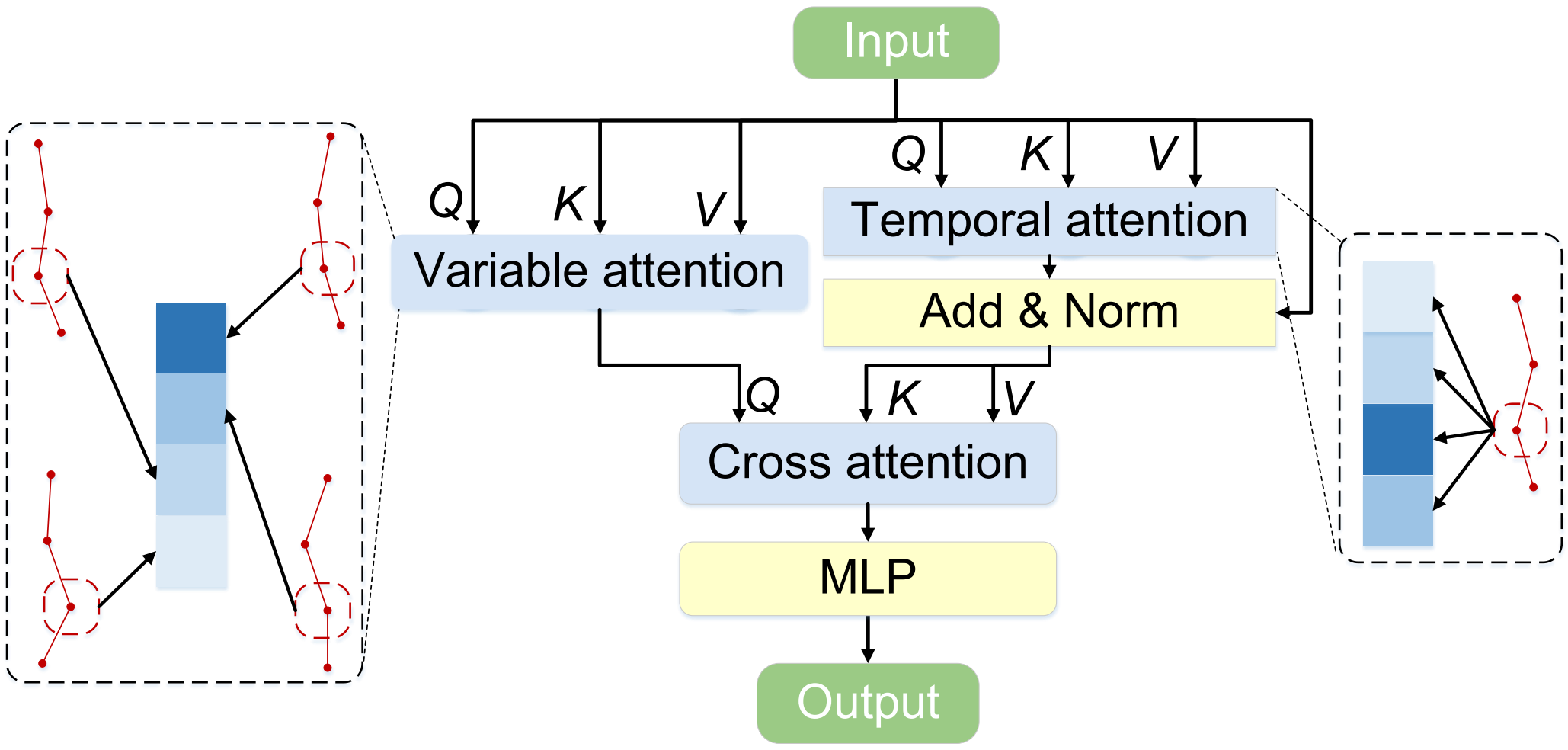

**Supplementary Figure 4:** The basic principles of the temporal-variable attention block.

## B Hyperparameter Analysis

**Supplementary Table 2** shows the main hyperparameters of GC-EdCastX. Hyperparameter analysis and tuning are crucial for the performance evaluation of GC-EdCastX. This section evaluates the impact of four important hyperparameters: hidden size, number of multi-head attentions, number of layers, and dropout rate. **Supplementary Figure 5** shows the hyperparameter analysis results. Based on the experimental results, the following conclusions can be drawn:

(1) The hidden size has a relatively small impact on the experimental results. The main reason is that while its size affects the extraction of background information, the degree of influence is not significant.

(2) Properly balancing the dropout rate can achieve better experimental results. On the one hand, a large dropout rate can lead to overfitting, limiting the model’s practicality. On the other hand, a small dropout rate can cause underfitting, hindering the model’s convergence.

(3) The number of multi-head attentions and the number of layers have a greater impact on the results. The main reason is that these two parameters affect the model’s ability to capture key information (such as temporal dependencies and variable correlations), thereby influencing the forecasting accuracy.

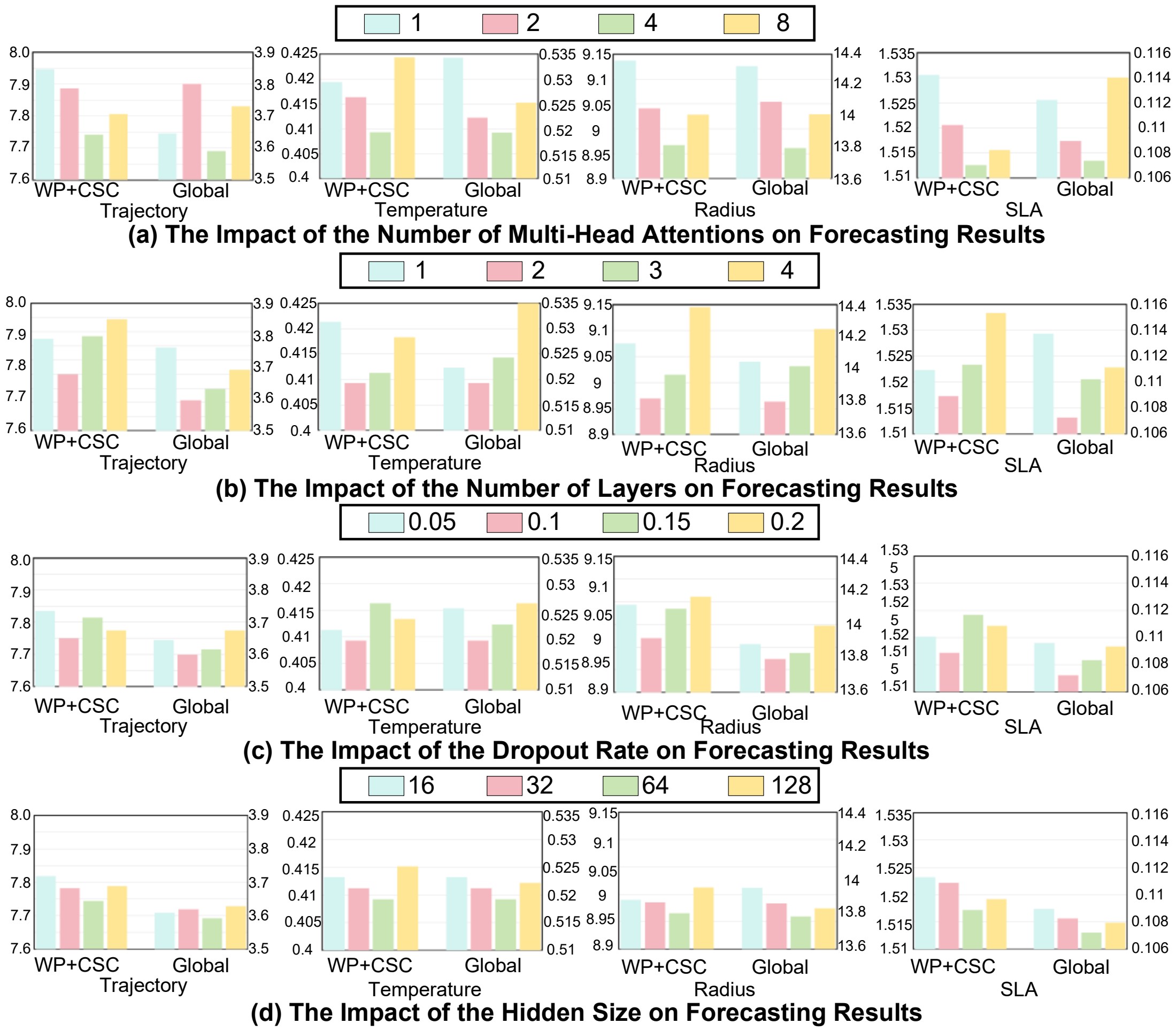

**Supplementary Figure 5:** The hyperparameter analysis results. The paper primarily evaluates the impact of four hyperparameters (hidden size, number of multi-head attentions, number of layers, and dropout rate) on the forecasting results.

**Supplementary Table 2:** The main hyperparameters of GC-EdCastX.

| Config | Values |
| --- | --- |
| Optimizer | Adam |
| epoch | 52 |
| $Epoch_{thre}$ | 1 |
| Hidden size | 64 |
| Number of multi-head attentions | 4 |
| Number of layers | 2 |
| Dropout rate | 0.1 |
| Sampling frequency | 3 |
| Learning rate | 0.002 |
| Learning rate schedule | MultiStepLR |
| Discount coefficient | 0.5 |
| Milestone | [2, 6, 11, 26, 41, 51] |

## C Efficiency analysis

This section evaluates the training cost of GC-EdCastX and several baselines (Eddy-Transformer, CSA-TA-GRU, and STID) under the same experimental settings. The batch size is set to 512, the experiments are conducted on an RTX 4090 GPU, and the recorded metric is the training time per epoch.

**Supplementary Table 3** presents the training time of different models. It can be observed that models incorporating background fields (GC-EdCastX and CSA-TA-GRU) require higher training costs, but this is entirely acceptable given the data sampling interval (one day). In addition, the extra cost leads to significant performance improvements, which further validates the core motivation of this paper, namely, spatio-temporal physics-enhanced deep learning.

**Supplementary Table 3:** The training cost of different models.

| Models | Train time(s/epoch) |
| --- | --- |
| GC-EdCastX | 2081.34 |
| CSA-TA-GRU | 2541.67 |
| Eddy-Transformer | 1397.65 |
| STID | 532.67 |

## D Experiments on Component Replacement

Although the core idea of this paper is to validate that physical information can effectively enhance the accuracy and generalization of deep learning in global mesoscale eddy forecasting, it is also necessary to further verify the effectiveness of different components specifically designed for GC-EdCastX. Therefore, in this section, we evaluate the forecasting performance when Background Encoder and Multi-Scale Transformer are replaced with other naive components. Specifically, in GC-EdCastX, Background Encoder is replaced with the CNN, while Multi-Scale Transformer is replaced with the GRU, the MLP, and the graph convolutional network (GCN), respectively. **Supplementary Figure 6** shows the overall Performance after Replacing Certain Components in GC-EdCastX. Based on the experimental results, it can be observed that other components are not as effective as the proposed Background Encoder and Multi-Scale Transformer. On the one hand, Background Encoder can fully extract background information from a global perspective, ensuring the quality of information fusion. On the other hand, Multi-Scale Transformer can effectively capture temporal dependencies and inter-variable correlations from the temporal features after integrating background information, thereby ensuring forecasting accuracy. Therefore, even with the introduction of the key idea of integrating physical information, the proposed model structure still provides strong support.

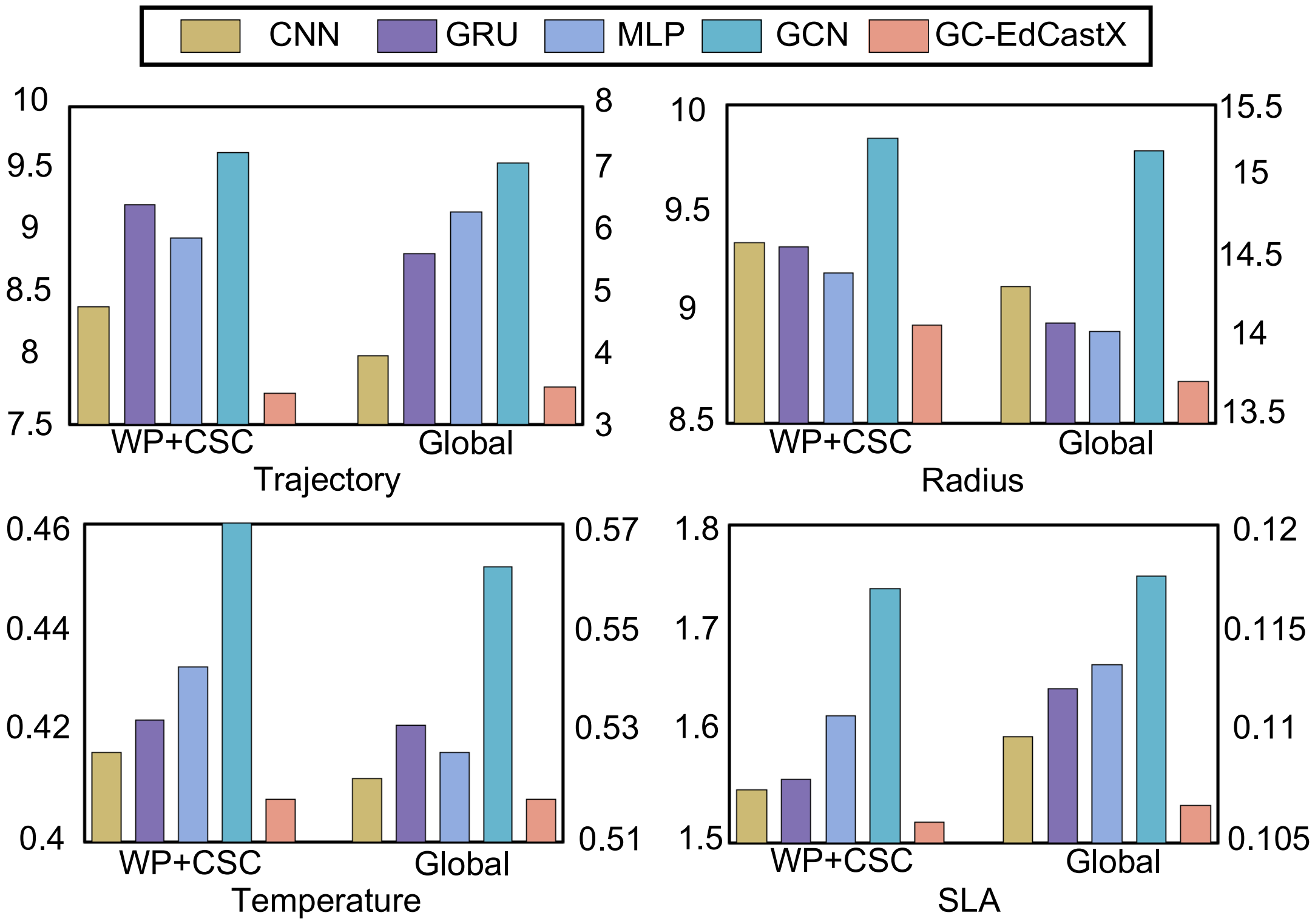

**Supplementary Figure 6:** Overall Performance after Replacing Certain Components in GC-EdCastX.

## E Visualization of Eddy's 10-Day Evolution and Forecasting Results.

Considering that the prediction model forecasts the eddy trajectory and its parameters for the next 10 days, this section visualizes the forecasting results on days 5, 9, and 11 from the initial day, to provide a more comprehensive understanding of the eddy’s evolution. **Supplementary Figure 7** illustrates the 10-day evolution of an eddy in the Western Pacific Ocean along with the model’s forecasting. **Supplementary Figure 8** illustrates the 10-day evolution of an eddy in the Kuroshio Extension, along with the model’s forecasting. **Supplementary Figure 9** illustrates the 10-day evolution of an eddy in the Gulf Stream, along with the model’s forecasting. **Supplementary Figure 10** illustrates the 10-day evolution of an eddy in the Antarctic Circumpolar Current, along with the model’s forecasting. The experimental results show that GC-EdCastX can accurately predict the eddy’s specific location and radius on each day, whereas the baseline models fail to achieve satisfactory performance.

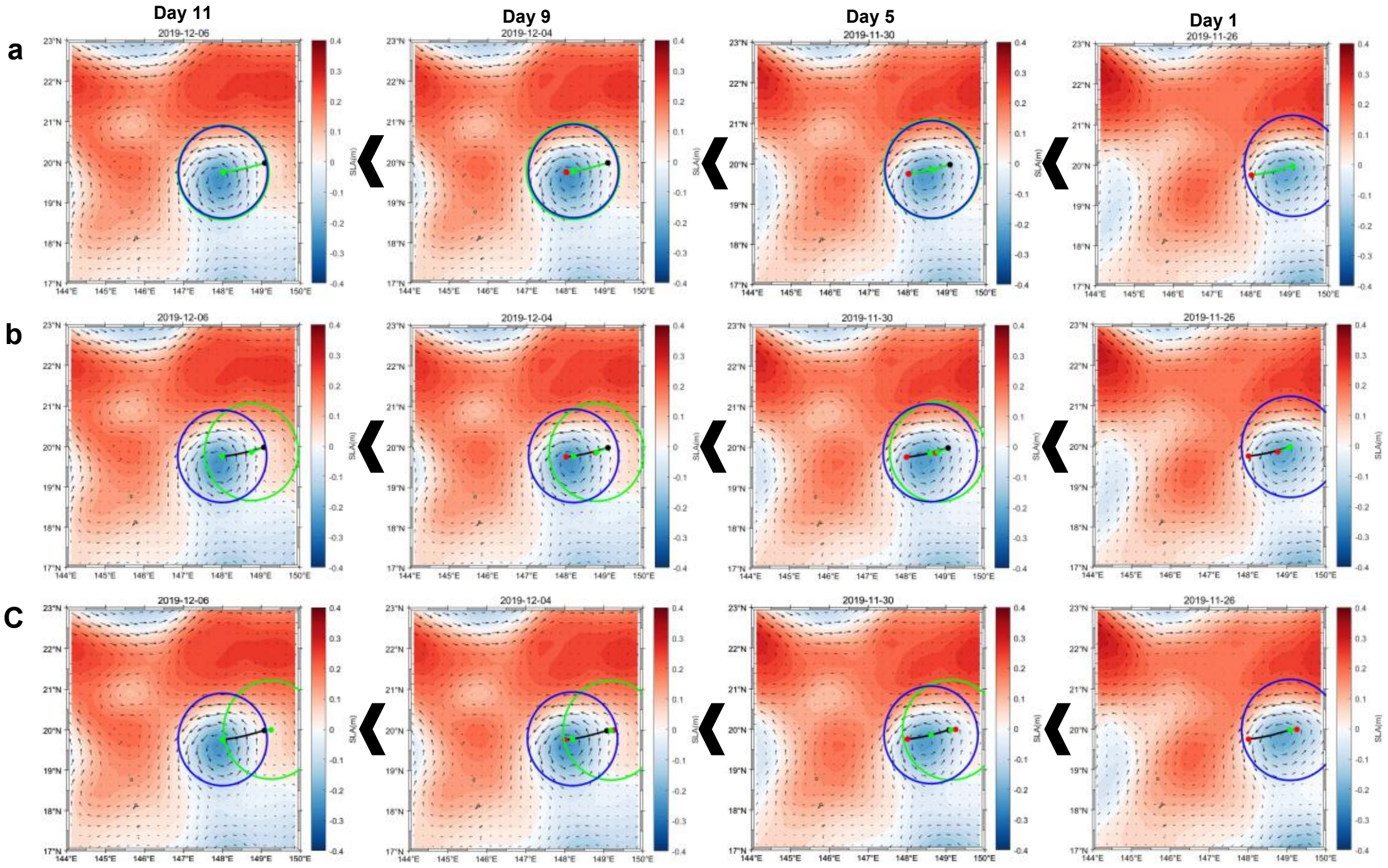

**Supplementary Figure 7:** The 10-day evolution of an eddy in the Western Pacific Ocean, along with the model’s forecasting results. **a,** The actual movement state of an eddy and GC-EdCastX’s forecasting results. **b,** The actual movement state of an eddy and the Eddy-Transformer’s forecasting results. **c,** The actual movement state of an eddy and the DLinear’s forecasting results.

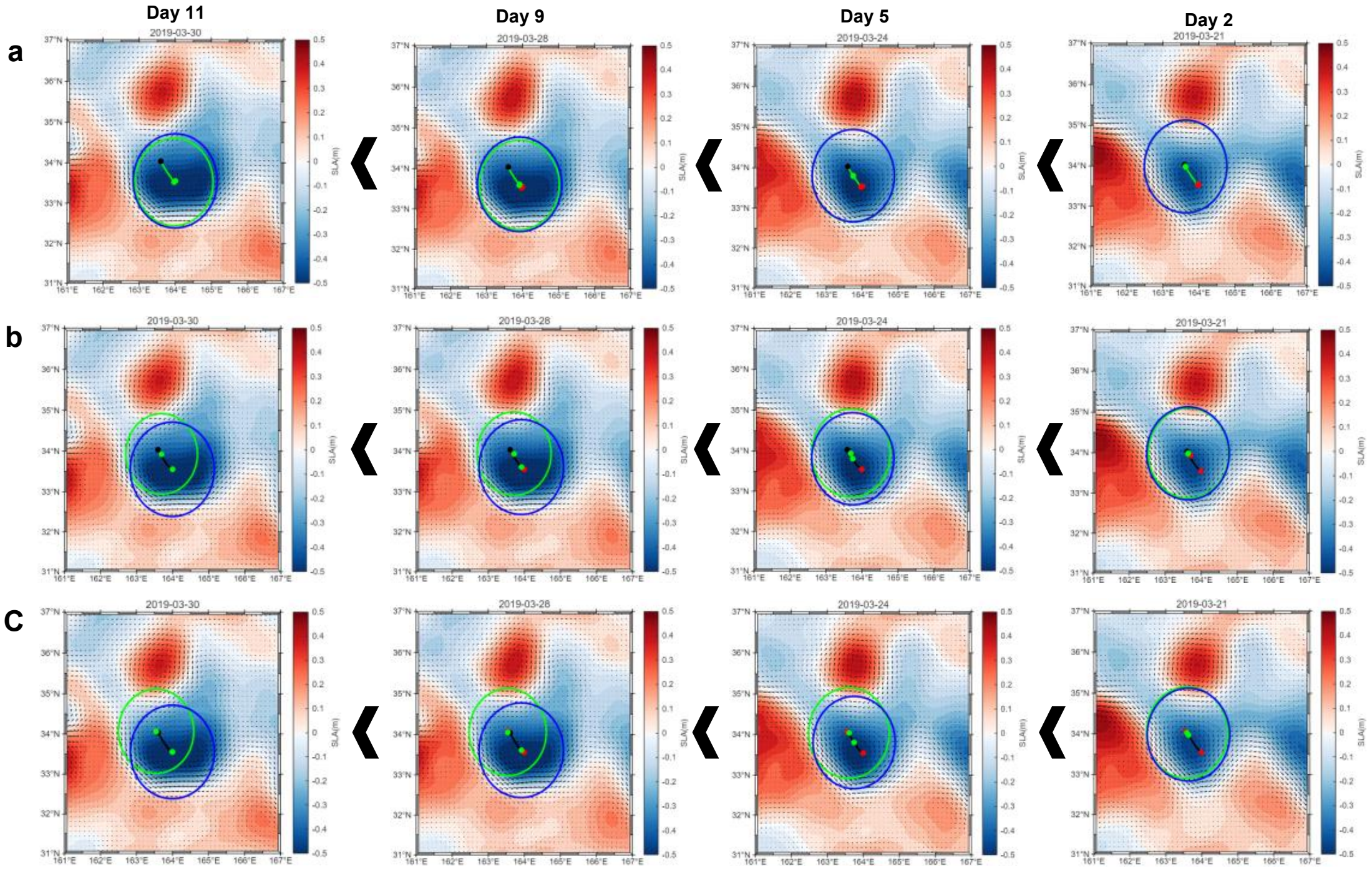

**Supplementary Figure 8:** The 10-day evolution of an eddy in the Kuroshio Extension, along with the model’s forecasting results. **a,** The actual movement state of an eddy and GC-EdCastX’s forecasting results. **b,** The actual movement state of an eddy and the Eddy-Transformer’s forecasting results. **c,** The actual movement state of an eddy and the DLinear’s forecasting results.

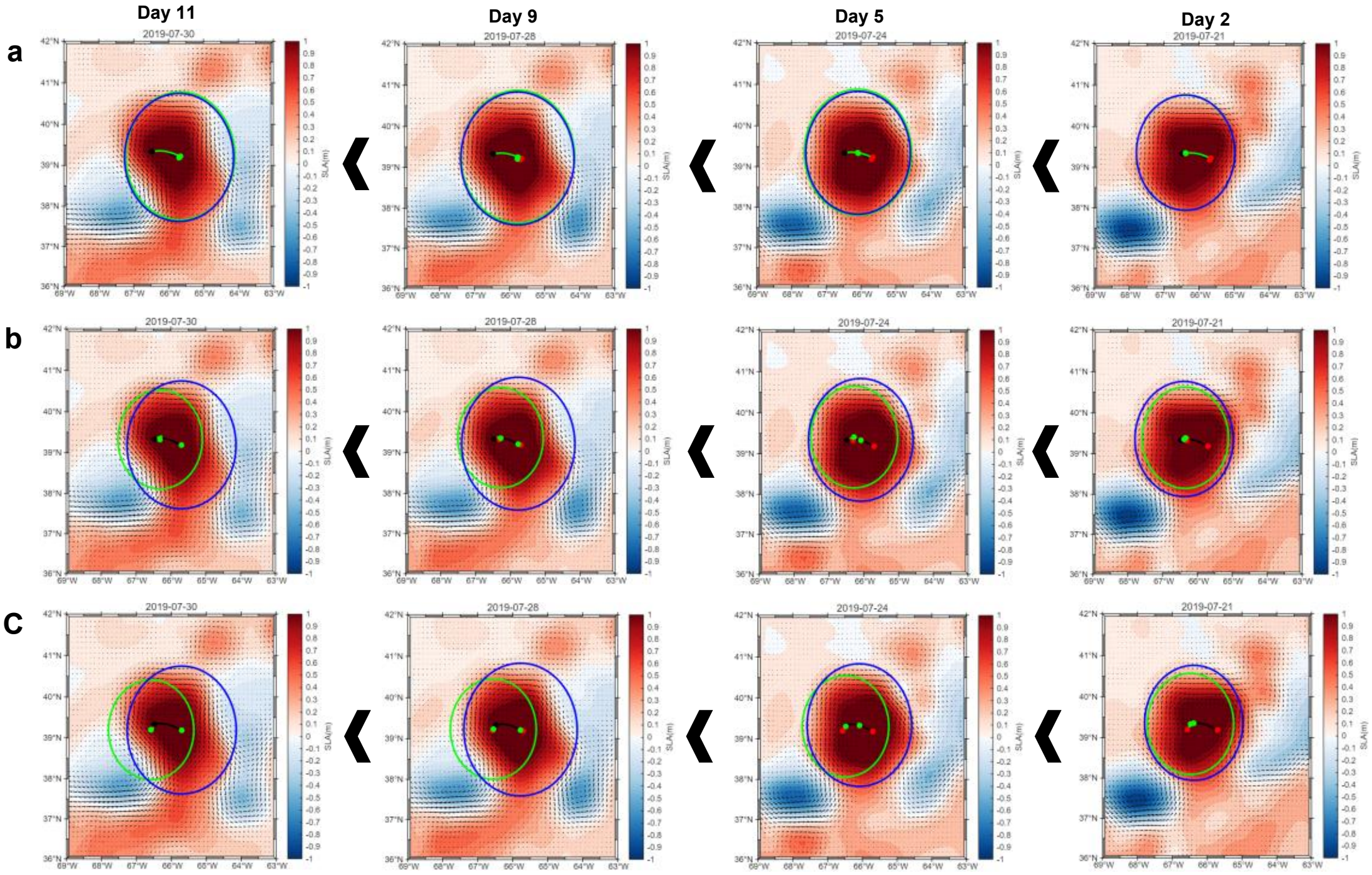

**Supplementary Figure 9:** The 10-day evolution of an eddy in the Gulf Stream, along with the model’s forecasting results. **a,** The actual movement state of an eddy and GC-EdCastX’s forecasting results. **b,** The actual movement state of an eddy and the Eddy-Transformer’s forecasting results. **c,** The actual movement state of an eddy and the DLinear’s forecasting results.

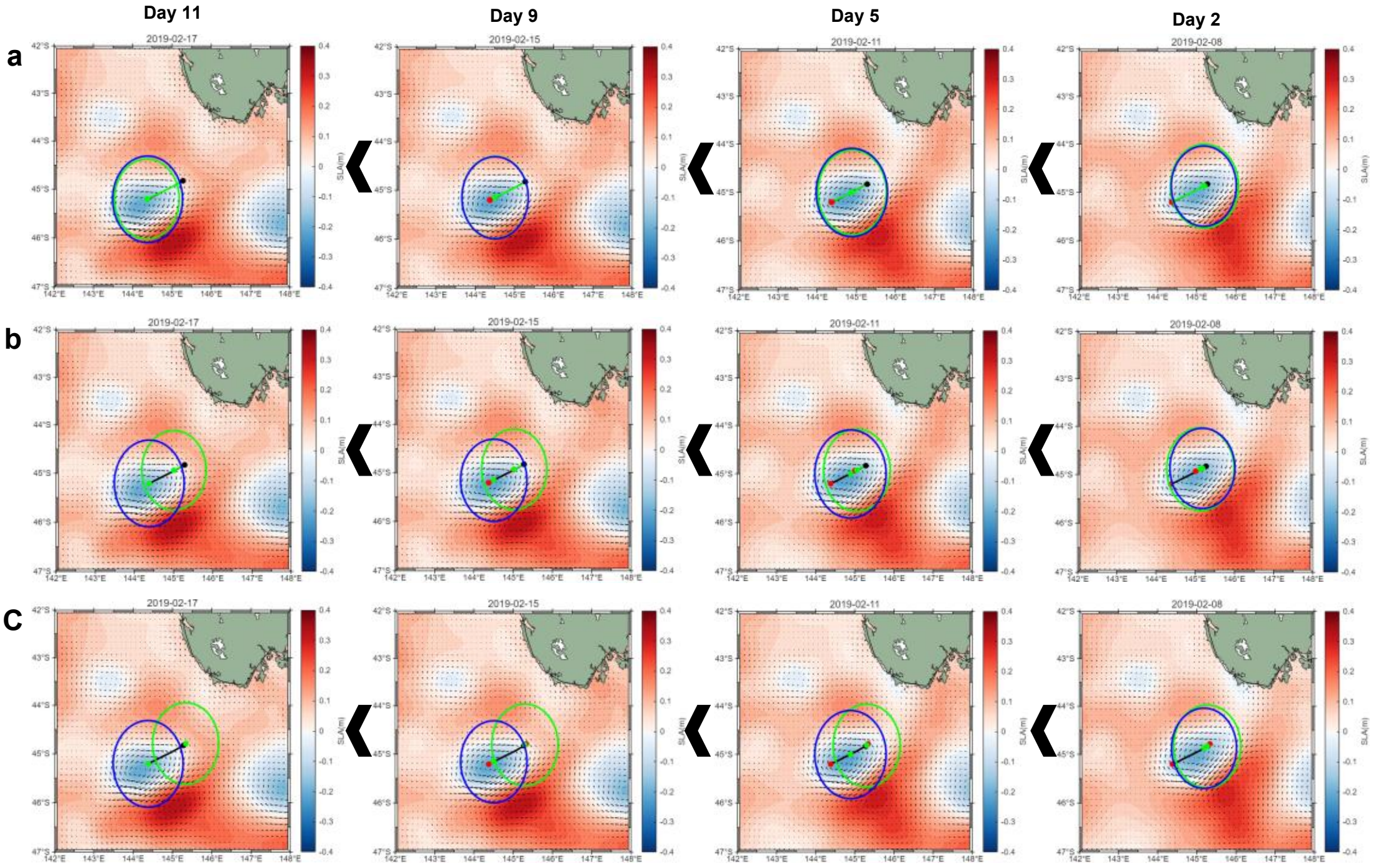

**Supplementary Figure 10:** The 10-day evolution of an eddy in the Antarctic Circumpolar Current, along with the model’s forecasting results. **a,** The actual movement state of an eddy and GC-EdCastX’s forecasting results. **b,** The actual movement state of an eddy and the Eddy-Transformer’s forecasting results. **c,** The actual movement state of an eddy and the DLinear’s forecasting results.

# F Visualization of Different Cases.

**Supplementary Figures 11–14** provide additional visualization examples of the forecasting performance of GC-EdCastX across different ocean regions, including comparisons between the predicted and actual eddy distributions at the regional scale, as well as the predicted and observed trajectories and states of individual eddies. These results further demonstrate that GC-EdCastX can accurately capture the spatial distribution, movement, and temporal evolution of mesoscale eddies across diverse oceanic environments. The consistent forecasting performance across different sea areas highlights the strong generalization ability and robustness of GC-EdCastX in global mesoscale eddy forecasting.

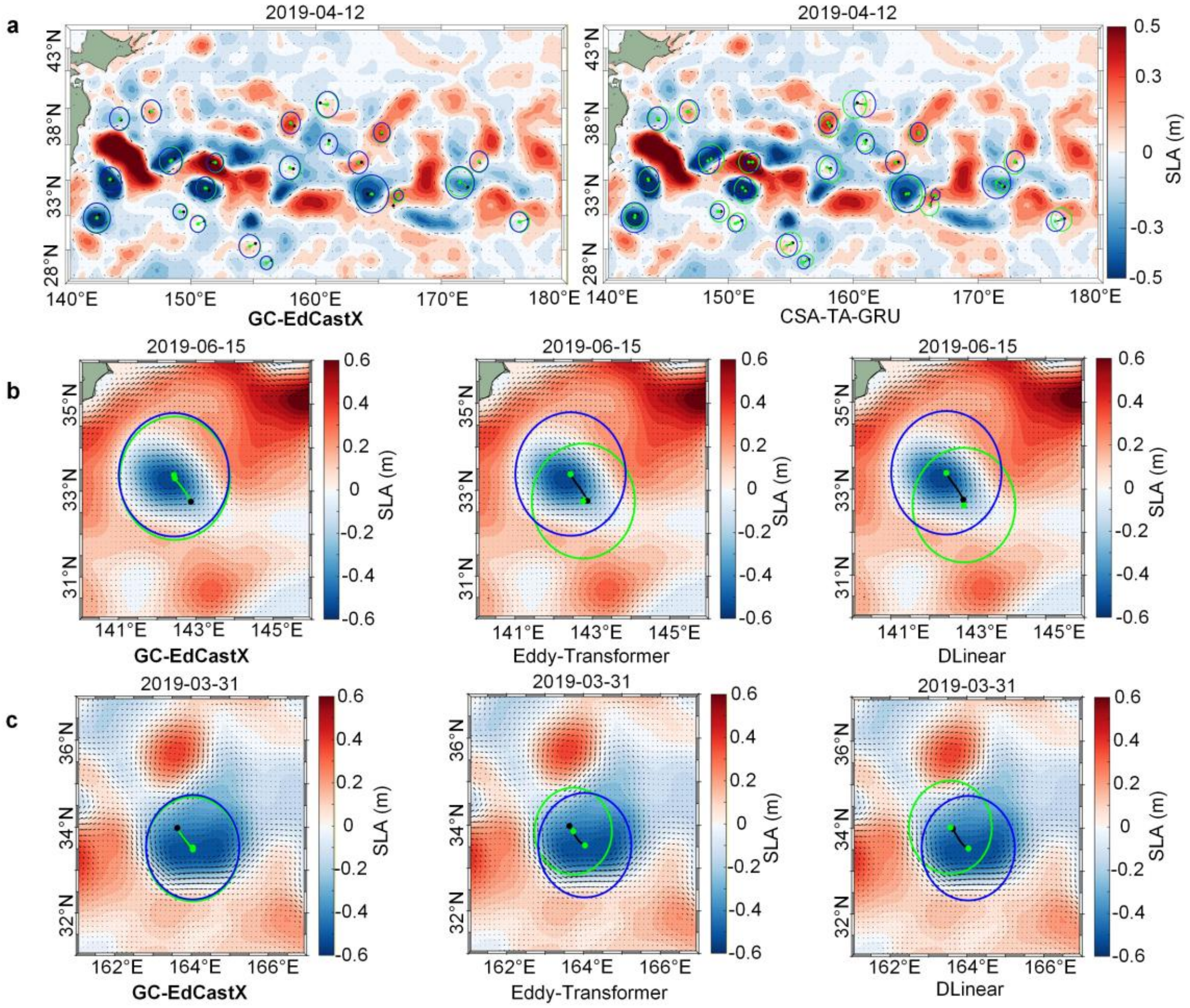

**Supplementary Figure 11.** Cases of the actual movement state of mesoscale eddies and forecasting results in the Kuroshio Extension. **a,** Cases of all eddies in the Kuroshio Extension region. **b** and **c,** Cases of several single eddies.

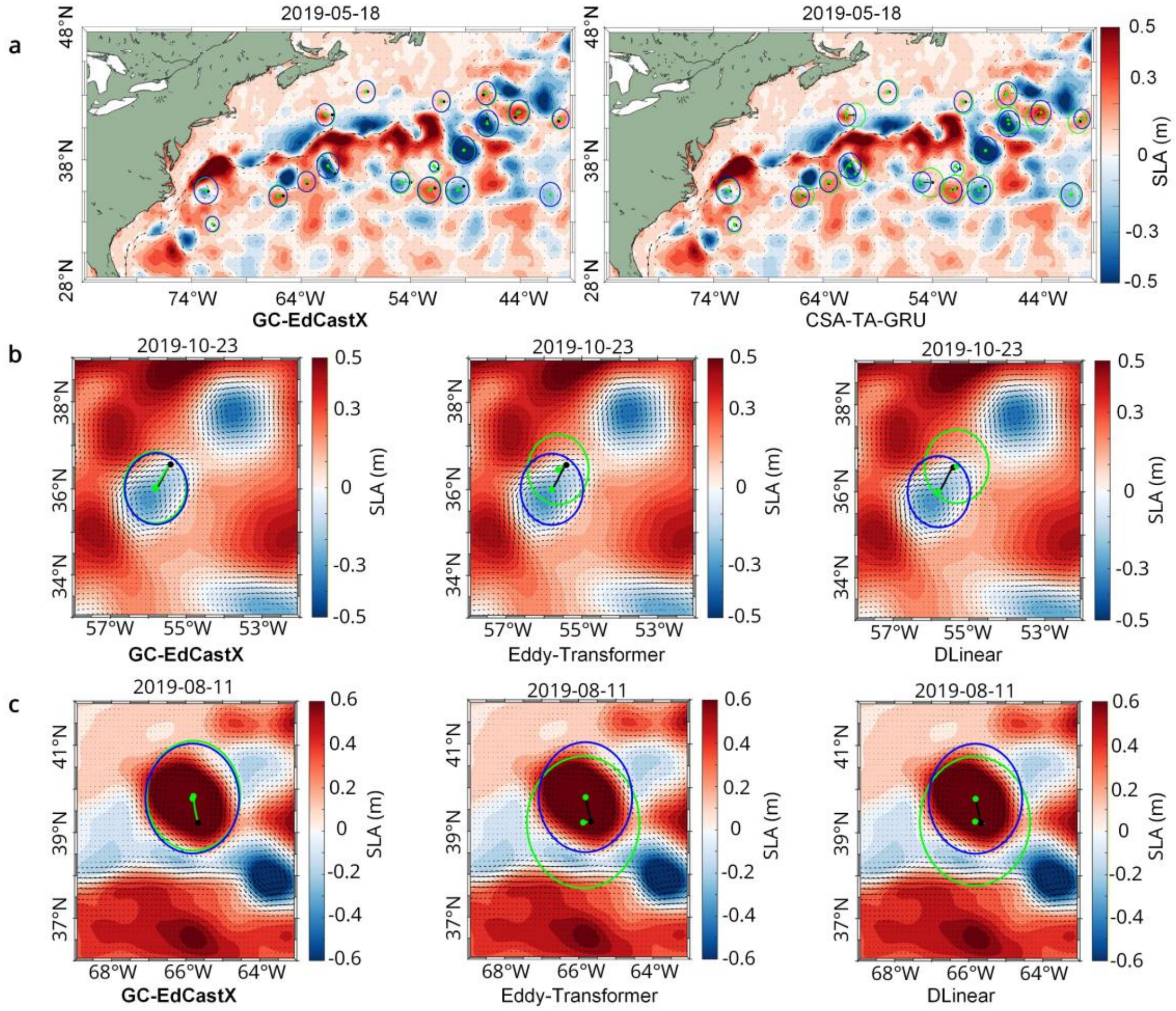

**Supplementary Figure 12.** Cases of the actual movement state of mesoscale eddies and forecasting results in the Gulf Stream. **a,** Cases of all eddies in the Gulf Stream region. **b** and **c,** Cases of several single eddies.

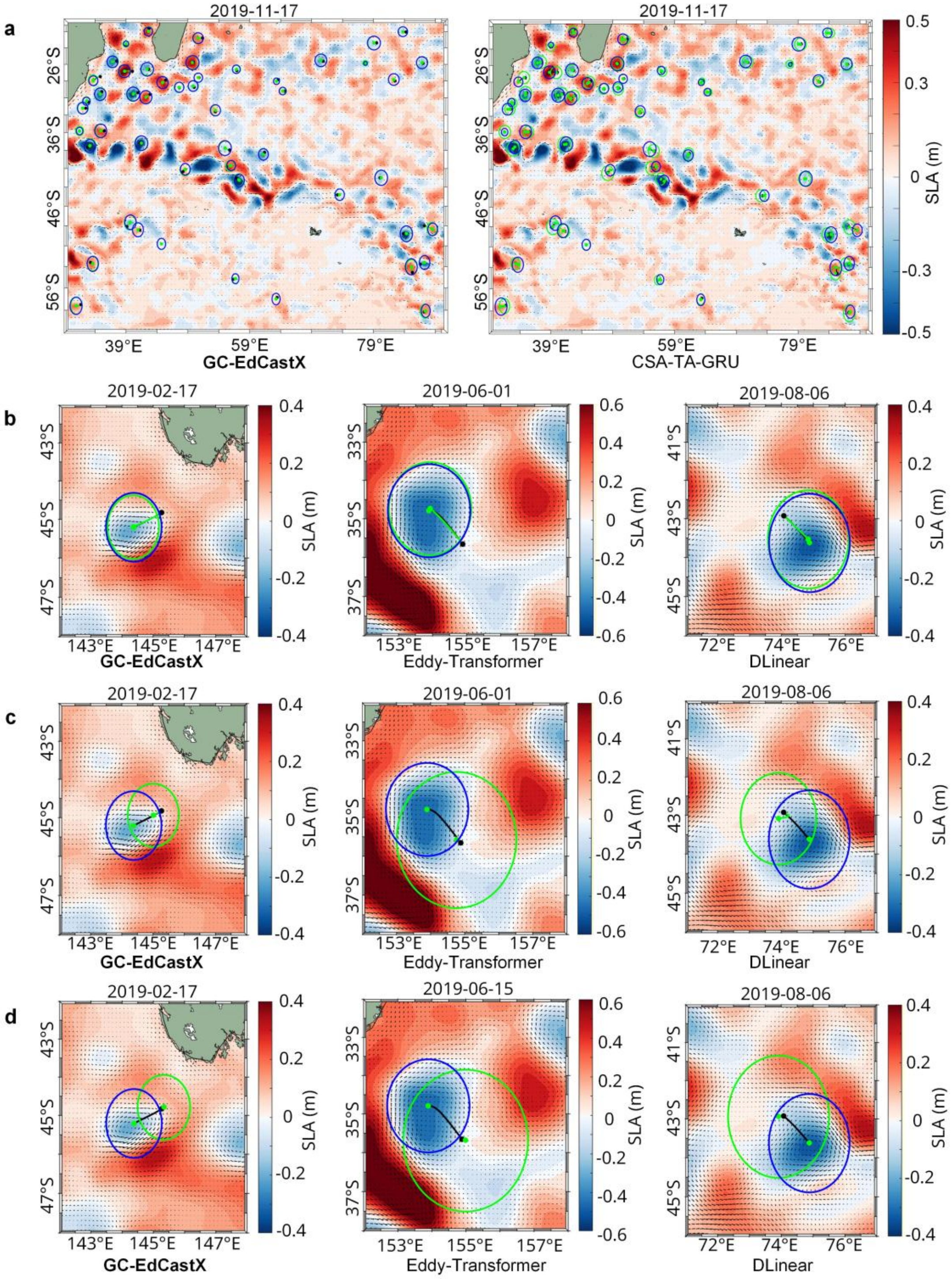

**Supplementary Figure 13.** Cases of the actual movement state of mesoscale eddies and forecasting results in the Antarctic Circumpolar Current. **a,** Cases of all eddies in the Antarctic Circumpolar Current region. **b-d,** Cases of several single eddies.

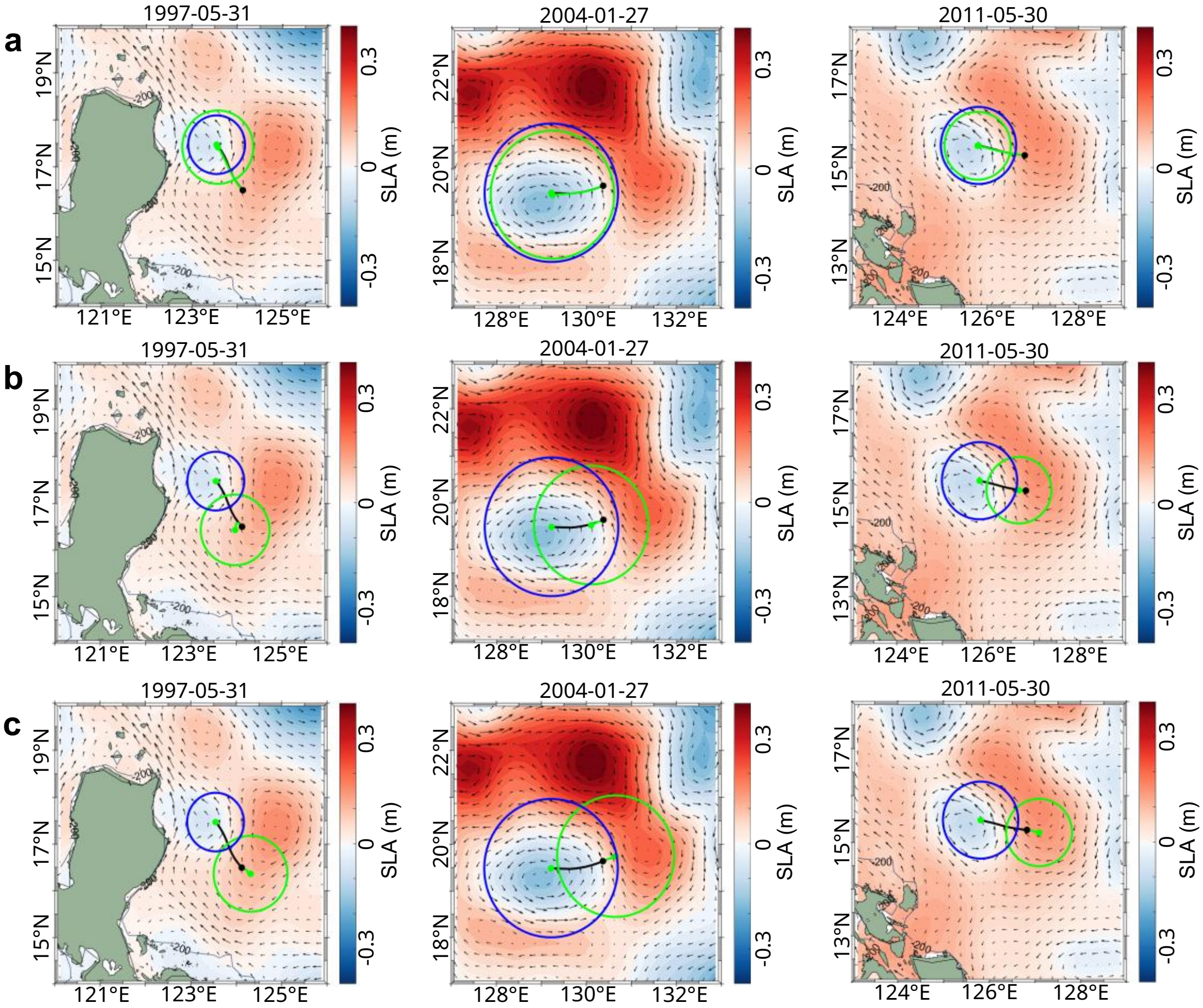

**Supplementary Figure 14.** Cases of eddy forecasting in the South China Sea and the Western Pacific Ocean. **a,** The actual movement state of mesoscale eddies and GC-EdCastX’s forecasting results. **b,** The actual movement state of mesoscale eddies and the Eddy-Transformer’s forecasting results. **c,** The actual movement state of mesoscale eddies and the Dlinear’s forecasting results.